\documentclass[preprint,12pt]{elsarticle}

\usepackage{appendix}
\usepackage{amsmath,amssymb,amsfonts}
\usepackage{amsthm}
\usepackage{mathrsfs}%
\usepackage{bbm}
\usepackage{algorithmic}
\usepackage{algorithm}
\usepackage{array}
\usepackage[caption=false,font=normalsize,labelfont=sf,textfont=sf]{subfig}
\usepackage{textcomp}
\usepackage{stfloats}
\usepackage{url}
\usepackage{verbatim}
\usepackage{graphicx}
\usepackage{multirow}

\usepackage{xcolor}
\usepackage{soul}
\usepackage{natbib}

\usepackage{rotating}

\usepackage{xcolor}
\usepackage{float}

\newtheorem{theorem}{Theorem}

\DeclareMathOperator{\EX}{\mathbb{E}}%

\usepackage{amssymb}
\usepackage{amsmath}

\journal{Expert Systems With Applications}

\begin{document}

\begin{frontmatter}

\title{Advancing Broad Learning Through Structured Feature Generation}

\author{Mario Mallea} 
\ead{mario.carlos.mallea@upc.edu}
\author{Àngela Nebot} 
\ead{angela.nebot@upc.edu}
\author{Francisco Mugica} 
\ead{Fmugica@cs.upc.edu}

\affiliation{organization={Universitat Politècnica de Catalunya},
            addressline={Soft Computing Research Group at the Intelligent Data Science and Artificial Intelligence Research Center}, 
            city={Barcelona},
            country={Spain}}

\begin{abstract}
Deep neural networks achieve strong performance in big data scenarios, while requiring extensive iterative parameter optimization, making them inefficient and suboptimal in scarce data scenarios. Broad Learning System (BLS) has gained popularity as an efficient, effective, and incremental learning model. BLS relies on independent and identically distributed random feature generation. Although efficient, the literature has shown that this approach can lead to suboptimal and redundant representations. 

This paper introduces Structured BLS (SBLS), a novel reinterpretation of BLS components. SBLS enhances latent features by incorporating a structured random basis, which provides a beneficial inductive bias that promotes neuronal specialization to learn specific patterns in the data while reducing the redundancy issue of the classic BLS.

Experimental results in various classification and regression datasets demonstrate that SBLS outperforms BLS in terms of performance, robustness to noise, and interpretability, while remaining efficient and easy to deploy. Our findings emphasize the need for focused feature generation through random weights in neural networks and reservoir computing. In fact, we are transitioning from a chaotic to a controlled exploration of patterns. Moreover, we illustrate how our approach can incorporate task-specific knowledge into neuron behavior by design. SBLS has practical implications for real-world applications that involve data scarcity. By refining the way randomness is exploited in neural networks, our work challenges the conventional wisdom that improved performance requires deeper architectures or complex optimization strategies. Instead, we show that intelligent feature generation can unlock significant gains at minimal additional cost \footnote{Our code is publicly available at: \url{https://github.com/MariodotR/StructuredBLS.git}.}.
\end{abstract}

\begin{highlights}
\item   Tackles randomness redundancy in broad learning systems with structured design.
\item	Improves accuracy compared to classic broad learning systems in classification and regression tasks.
\item	Addresses the lack of robustness in random neural architectures when faced with noise and scarce data.
\item	Structured network design produces interpretable feature maps, enabling transparent AI decisions
\end{highlights}

\begin{keyword}
Broad learning system, randomized neural networks, random features, feature generation.
\end{keyword}

\end{frontmatter}

\section{Introduction}

Deep neural networks (DNNs) \cite{LeCun2015DeepL} have transformed machine learning by constructing high-dimensional latent spaces where data becomes more separable \cite{zhang2017understandingdeeplearningrequires}, allowing the extraction of hierarchical representations crucial for solving classification and regression tasks \cite{dnn,10089461}. DNNs are exceptionally useful in big data scenarios, although they lead to substantial computational costs and require extensive hardware resources and training time. However, when data is limited, standard DNNs often struggle with generalization and overfitting \cite{9412492,SAFONOVA2023103569}, rendering them impractical without auxiliary techniques such as data augmentation \cite{karras2020traininggenerativeadversarialnetworks}, transfer learning \cite{pan2020transfer}, or self-supervised learning \cite{10735188}, among others. This issue is further exacerbated in applications where data collection is expensive or infeasible \cite{hagos2019transferlearningbaseddetection}. 

Broad Learning System (BLS) \cite{blsmethod} offers an efficient alternative, particularly for data-scarce scenarios. Instead of deep hierarchical layers, BLS constructs a wide, shallow network with random feature mapping followed by linear optimization. Despite its simplicity, BLS effectively projects data into high-dimensional spaces where meaningful transformations occur. Therefore, BLS is attractive because it overcomes the limitations inherent in DNNs, such as the high computational complexity during training and the problem of the vanishing gradient \cite{universal}. Classic BLS relies on random features generated through independent and identically distributed (i.i.d.) sampling. In this paper, we reinforce the claim that, although computationally efficient, this reliance on randomness can lead to several drawbacks. Firstly, the generated features may not accurately capture the underlying data structure, leading to unrealistic, redundant, and suboptimal representations \cite{elasticnet, semimanifold, YANG2023121914,w14213374, blsmethod}. Furthermore, although these random features mimic the behavior of a DNN in a wide width limit \cite{aguirre2024random}, they do not offer the same benefits in terms of architecture changes. 
Although architectural reformulations are possible in BLS \cite{universal}, the random nature of the features renders them theoretically equivalent \cite{blsmethod}, and similar results are observed in practice.

Previous research on BLS has focused mainly on reducing redundancies by regularizing the learning process \cite{elasticnet,semimanifold, discriminativegraph,chen2020minimum}.  However, the inherent randomness of feature generation has remained unaddressed, even among other randomized neural networks or machine learning models which use random features. This research aims to fill this gap by introducing a structured approach to feature generation in BLS. We term our method Structured BLS (SBLS). SBLS replaces random feature mapping with a designed function basis based on well-known functions such as Gaussian, Sigmoid, or Gelu. Through SBLS, we can induce a beneficial inductive bias, leading to improved performance, robustness, and interpretability of the model. Our approach redefines the BLS concepts of the dimension of the node (or neuron) and the number of node groups. In our perspective, node dimensions are employed to establish distinct patterns among data features, forming node groups that smoothly transition between sparse and dense representations. The fundamental computational efficiency of BLS is preserved by maintaining linear learning via the pseudoinverse matrix, and the bases required are predefined and automatically defined through the new definitions of nodes and their groups.  Therefore, we enable new possibilities for feature design while avoiding the introduction of additional hyperparameters, thus ensuring that the system remains easy to deploy.

To show the robustness and practical relevance of our proposed SBLS framework, we provide a thorough experimental evaluation against both classic BLS and several state-of-the-art machine learning methods. Our analysis spans diverse datasets and tasks, encompassing both classification and regression, to highlight the versatility of SBLS. In particular, we show that SBLS outperforms classical BLS by producing more coherent feature representations, leading to higher classification accuracy, improved robustness against noise, and enhanced interpretability. In addition, the proposed framework shares its advantages with respect to regression tasks. Providing a model that is not only more accurate, but also resilient to variations in the input data. This robustness is critical in applications where data are scarce or where measurement noise can significantly impact model performance. We also show an additional strength of SBLS, which is its ability to incorporate prior domain knowledge directly into feature design. By constructing basis functions that mirror the properties of known problems, the model can be customized to emphasize the most informative features for a given task. This capability is especially valuable in domains with limited datasets, where leveraging expert insight can provide a decisive edge over purely data-driven approaches.

In summary, our progress in BLS illustrates how the model embodies the intuitive concept of learning to combine patterns, emphasizing the importance of feature design in randomized neural networks. The main novelties and advantages are as follows.

\begin{itemize}

\item We present SBLS (Sec. \ref{sec:SBLS}), the first randomized neural network that uses a more comprehensive completeness basis to cover the data's feature space and define the model's architecture.

\item We show that SBLS has the universal approximation property (Sec. \ref{sec:uni}).

\item SBLS consistently enhances performance (Sec. \ref{sec:per}) and effectively manages high-dimensional data through dimensionality reduction (Sec. \ref{sec:highdim}), outperforming BLS and other machine learning techniques.

\item SBLS exhibits superior interpretability properties (Sec. \ref{sec:inc}) and demonstrates improved noise robustness (Sec. \ref{sec:robus}) compared to BLS.

\item Unlike BLS, SBLS can integrate task-specific knowledge directly into feature design (Sec. \ref{sec:prior}), allowing for greater customization and enhanced performance on specialized tasks.

\item SBLS maintains the core strengths of the original BLS, including its computational efficiency (Sec. \ref{sec:eff}) and fast incremental learning properties (Sec. \ref{sec:inc}), making it suitable for dynamic and resource-constrained environments.
\end{itemize}

\section{Related work}\label{secrw}

\paragraph{\textbf{Randomized and Closed-form Models}}

Randomized neural networks and closed-form solutions are emerging as powerful tools to address the limitations of deep neural networks \cite{bolon2024review}. For example, \cite{mcdonnell2023ranpac} uses a frozen random projection to enhance linear separability, which is crucial for class prototype continual learning. Similarly, this overparameterization is beneficial in randomized graph neural networks \cite{donghi2024investigating}. Recent advancements have improved the utilization of randomized features, particularly in long-term time series analysis, where temporal residual connections in residual echo state networks optimize the process \cite{ceni2024residual}. Closed-form solutions also provide significant advantages. For example, a meta-learning approach for few-shot image classification uses a simple closed-form solution over a convolutional model \cite{bertinetto2018meta}. In recommender systems, simple autoencoders with closed-form solutions have achieved state-of-the-art results \cite{steck2019embarrassingly}. Furthermore, closed-form solutions have been used to address challenges such as class distribution skew in federated learning \cite{dai2024fedcfc}.

\paragraph{\textbf{BLS Extensions}} BLS is an improved architecture of the random vector of the functional link net \cite{stochastichoice} with many possible variations on the global connection of nodes \cite{universal}. Many recent advances in BLS focus on incorporating regularization terms to enhance the discriminative properties of the latent space by exploiting desired manifold properties. These regularization terms are designed to tackle diverse related learning tasks, including Domain Adaptation \cite{gong2024ciabl}, Self-supervised Learning \cite{guo2024incremental}, Cross-domain Learning \cite{yuan2021domain}, and Transductive Transfer Learning \cite{yang2018transductive}. The primary goal is to develop a robust classification model using a limited subset of labeled or unlabeled data from the target domain. This involves extending the base MSE loss obtained from all labeled data in the source domain with additional regularization terms based on manifold learning \cite{discriminativegraph}. For instance, \cite{discriminativegraph} introduces graph regularization to preserve the geometric structure of the data. Similarly, \cite{semimanifold} employs manifold regularization to propagate label information from labeled to unlabeled data. \cite{chen2020minimum} focuses on minimizing intra-class variance and maximizing inter-class separability through regularization. Furthermore, \cite{elasticnet} proposes two discriminative elastic-net regularization terms, which improve the margin between classes for better classification accuracy.  Although these techniques have improved classification accuracy, they only partially address the limitations of using i.i.d. random features, which the literature reports lead to redundant and suboptimal representations \cite{discriminativegraph,semimanifold,chen2020minimum,elasticnet, feng2018fuzzy}. Regularization plays an important role in practical applications, notably, all these advancements can be applied in our approach, as we preserve the minimum mean square error optimization criterion of BLS.

Recent research has focused on improving BLS robustness by introducing new strategies to handle noise and outliers. \cite{selfpaced} enhances robustness by prioritizing easier samples during training and progressively incorporating more challenging ones, allowing the system to be less sensitive to noisy data. An alternative convex optimization is used to solve this reweighting problem. Additionally, \cite{maximumCorrentropy} adopts a maximum correntropy criterion (C-BLS) to address outlier sensitivity. However, this approach introduces computational complexity due to the need for an appropriate kernel size. Additionally, a fixed-point algorithm is employed to fit the final layer of BLS.  Despite these improvements, the central mechanism of feature generation remains underexplored. The reliance on random sampling restricts the model’s ability to capture structured and meaningful patterns, which are essential for performance, robustness, and interpretability. Note that the term 'structured' in SBLS refers to a design decision, not an emergent property of the adaptation strategy. \cite{xia2022metalearning}.

\paragraph{\textbf{Related Randomized Methods}} The Gaussian function has been applied in various contexts to model relationships. C-BLS employs a Gaussian kernel to measure the similarity between estimated and target values. Fuzzy-BLS \cite{feng2018fuzzy} uses a Gaussian membership function to represent the degree of membership of the data points within a fuzzy set. Similarly, Gaussian kernels are commonly used in radial basis function networks \cite{Broomhead1988RadialBF}, kernel ridge regression \cite{NIPS2017_61b1fb3f}, and kernel SVMs \cite{keerthi2003asymptotic} to quantify the similarity between an input data point and the center of each hidden neuron, usually representing a prototype or cluster center. In contrast, our method applies Gaussian, Sigmoid, or Gelu curves directly to shape a specific pattern, modeling the contribution among data features rather than measuring proximity to predefined centers in input space as previous work.

More generally, random feature generation has been applied in several fields \cite{review,survey}, including randomized linear algebra \cite{murray2023randomized}, function approximation \cite{Williams2024ExpressivityON}, kernel ridge regression \cite{NIPS2017_61b1fb3f}, and large-scale kernel machines such as SVMs \cite{NIPS2007_013a006f}.
In these cases, features are typically constructed using techniques like Fourier transforms to ensure that the inner product between data points closely approximates desired positive shift-invariant kernels. \cite{Choromanski2018TheGO} demonstrated that orthogonal estimators outperform i.i.d. sampling under specific conditions related to the associated Fourier distribution. In addition, Quasi-Monte Carlo methods have been used to enhance convergence rates using deterministic sequences \cite{JMLR:v17:14-538}. In addition, \cite{10.5555/3044805.3044895} improved the polynomial kernel approximation by using compact and structured random matrices, which are specifically designed to capture the eigenstructure of the exact kernel space. However, these methods typically treat feature generation as an independent process and do not exploit the potential gains of a structured exploration of the feature space.

\paragraph{\textbf{Novelty}} Existing research has significantly advanced regularization and robustness in BLS to address issues stemming from random features, such as redundancy, lack of information, or variability. However, random feature generation has typically been regarded as fixed and independent of all those improvements.  Our work addresses this gap by introducing a structured approach that reshapes the way features are generated. 

In addition, in other areas, random features have been analyzed in terms of their spectral properties, but their application has largely been confined to isolated feature extraction processes with few modifications such as orthonormalization. In contrast, our approach embeds structured feature generation as a core component of the broad learning paradigm rather than an ancillary preprocessing step. 

To the best of our knowledge, our approach is novel; we are the first to enhance BLS through a systematic exploration of the feature space. We will show experimentally that this structured methodology not only imposes a beneficial inductive bias, enabling the model to capture distinct patterns across data, but also facilitates the integration of task-specific knowledge.

\section{Preliminaries: Broad Learning System}\label{secp}

We begin by denoting the input data set $\boldsymbol{X} \in \mathbb{R}^{N \times D}$ and the target $\boldsymbol{Y} \in \mathbb{R}^{N \times C}$, where $N$,$D$, and $C$ are the number of observations, features, and labels or real-valued targets, respectively. The BLS estimator of $\boldsymbol{Y}$ is basically a linear mapping ($A\hat{W}$), where $A$ will be defined in terms of the data, and the learned weights $\hat{W}$ correspond to the minimum of the mean square error optimization criterion (Eq. \ref{eq:optimization}).

\begin{equation}
    \label{eq:optimization}
    \hat{W}= \underset{W}{\text{argmin}} ||  \boldsymbol{Y}  - A W||^2_2 + \lambda ||W||^2_2.
\end{equation}

Considering the hyperparameter $\lambda$ to control the regularization effect. The neural network architecture embedded in $A$ is defined by the feature and enhanced nodes. First, BLS defines $n$ groups of feature nodes, each of which is denoted by $Z_L$ corresponding to a random linear mapping from the feature space of dimensionality $D$ to a latent space with dimensionality $d$:

\begin{equation}
\label{eq:featurenodes}
    Z_L= \boldsymbol{X} R^L+\beta^L, \quad L=1, \ldots, n,
\end{equation}

\noindent where $R^L = [R^L_1| \dots |R^L_d] \in \mathbb{R}^{D \times d}$ and $\beta^L \in \mathbb{R}^{d}$ are randomly generated from an i.i.d. standard normal distribution. In addition, consider all feature node groups as $Z^n \equiv\left[Z_1, \ldots, Z_n\right]$. 

\begin{figure}[ht]
    \centering
    \includegraphics[height= 5 cm,,width=9 cm]{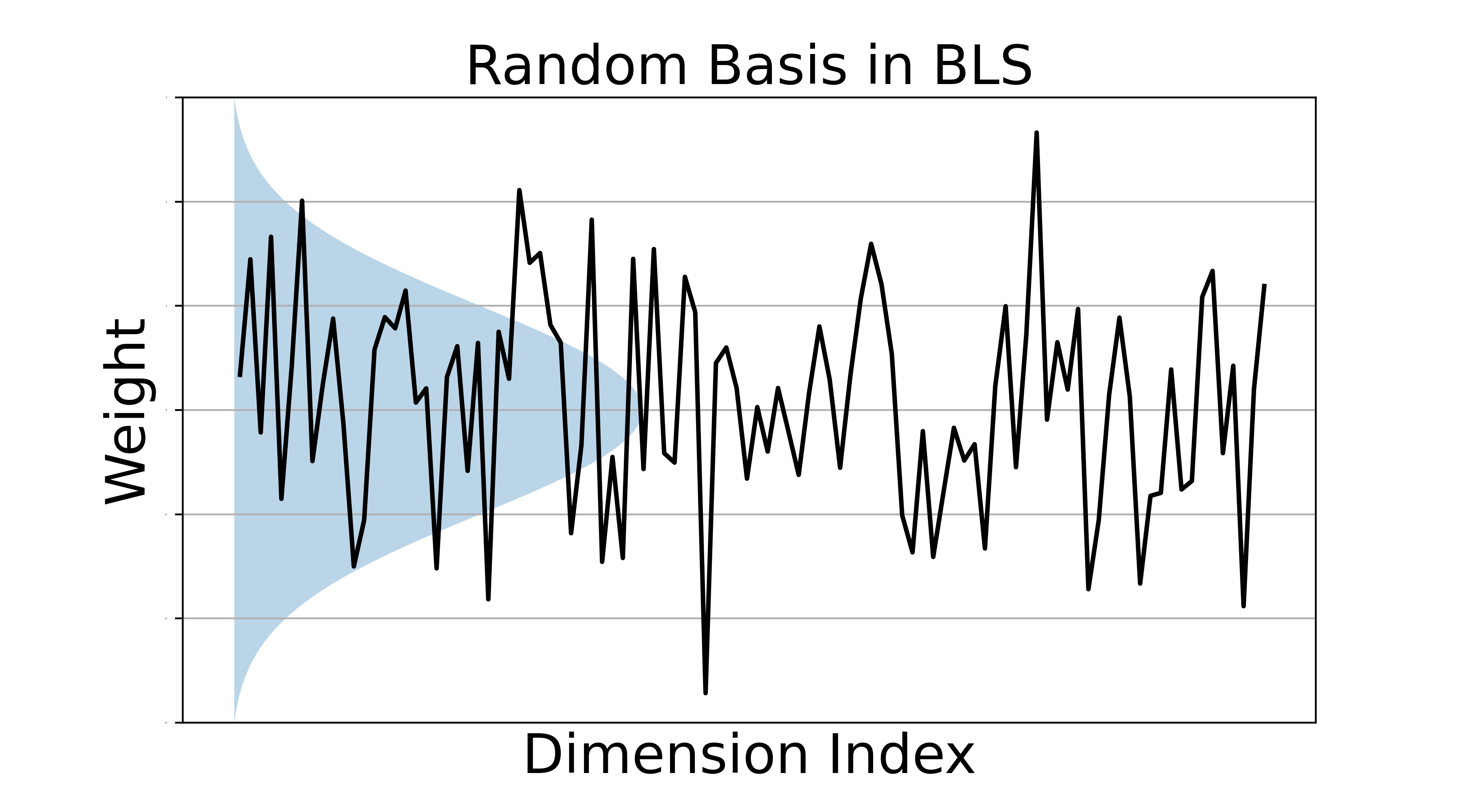}
    \caption{Visualization of the conventional random feature vector $B_j^L$ in BLS. Note that each dimension is i.i.d. sampled from a normal standard distribution.}
    \label{fig:randombls}
\end{figure}

In this part, we are going to introduce a different point of view to construct a parallelism with our approach. Note that, given a data observation $\boldsymbol{X}[i,:]=\boldsymbol{x_i}$ for some $i\in \{1,\dots,N \}$, each entry $[i,j]$ of $Z_L$ is a dot product between the data observation $i$ and the feature generated $j$: 

\begin{equation}
    \label{eq:featurenodeasbasis}
    Z_L[i,j] = \boldsymbol{x_i} R^L_{j} \quad \forall j \in \{1,...,d\},
\end{equation}

\noindent recalling the random nature, we write $R^L_{j}[k]\sim \mathcal{N}\left(0, 1\right) \quad \forall k \in \{1, ...., D\}$. To clarify this definition, the feature vector $R^L_{j}$ can be visualized in Fig. \ref{fig:randombls}. Observe that, while it is technically imprecise to connect points across dimensions, it is important to emphasize that the transitions between consecutive dimensions are probably not smooth.

To conclude the development of architecture $A$, $m$ enhanced node groups are defined. Each of them (denoted by $H_L$) is a combination of the feature node groups. This combination is a nonlinear random mapping from the latent space of the concatenation of all the feature node groups to a new latent space of dimensionality $d$. Mathematically, we have the following expression: 

\begin{equation}
    H_L= \phi(Z^n R^L+\beta^L), \quad L=1, \ldots, m,
\end{equation}

\noindent where $\phi$ represents a nonlinearity, while $R^L \in \mathbb{R}^{nd \times d}$ and $\beta_{h}^L \in \mathbb{R}^{d}$ are randomly generated in the same way as we presented for feature nodes. Similarly, all enhanced nodes are written as $H^m = \left[  H_1, \ldots, H_m\right]$.

Finally, after completing the phase of computing the predefined features embedded in $A$, the broad model applies a linear learning phase, where BLS can be represented by an equation of the form: 

\begin{equation}
\label{eq:linearlearning}
    \boldsymbol{Y} \approx A\hat{W} =\left[Z^n \mid H^m\right] \hat{W}; \; \hat{W}=\left[Z^n \mid H^m\right]^{+} \boldsymbol{Y},
\end{equation}

\noindent where $+$ denotes the pseudo-inverse, which can be easily computed using the ridge regression approximation \cite{blsmethod}.  

\section{Structured Broad Learning System}\label{sec:SBLS}

\begin{figure}[!t]
\centering
\includegraphics[height= 2.6in,width=5in]{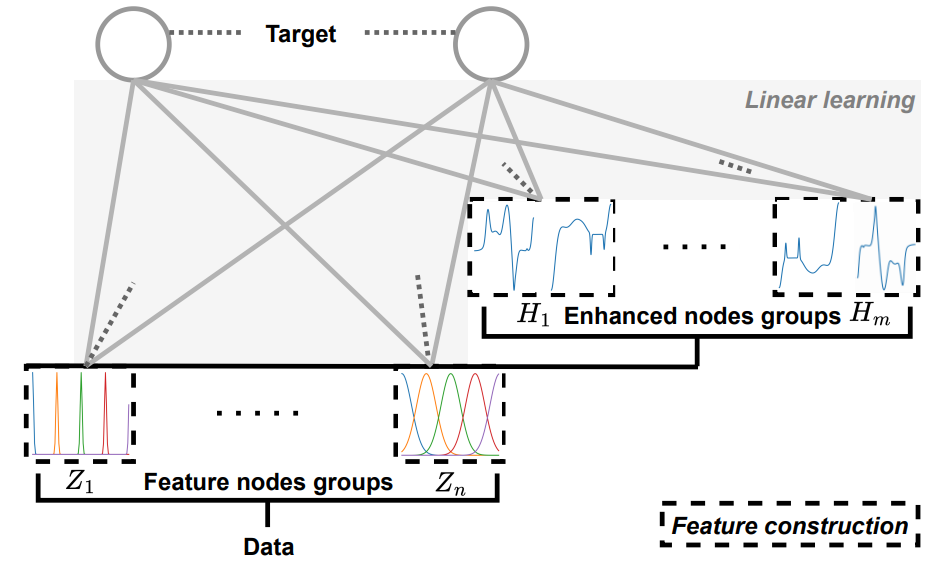}
\caption{Structured Broad Learning System (SBLS) framework. The model consists of multiple groups of feature nodes $Z_1, \cdots,Z_n$ derived from structured transformations of the input data, and enhanced nodes $H_1, \cdots, H_m$ that further enrich the representation. All feature groups are linearly connected to the target, emphasizing efficient training while allowing expressive, structured feature construction.
}
\label{fig:methodarq}
\end{figure}

The proposed method Structured Broad Learning System (SBLS) introduces a novel approach to feature generation within BLS. First, we substitute the random linear mapping by a designed function, we say a basis ($B$). We followed a structured order to define each function. Second, we redefine the enhanced layer to select some bases and linearly combine them based on random weights. From this novel perspective, we reinterpret the role of the latent dimension $d$ in the classical BLS as the number of candidate patterns. Additionally, we redefine the feature groups as various approaches to design the basis and replace the multiplication of random matrices in the enhanced nodes with a combination of curves. This framework is illustrated in Fig. \ref{fig:methodarq}. This diagram illustrates a model in which raw data is converted into feature node groups with various patterns. These are further processed into enhanced node groups for integration. Subsequently, a linear learning layer aligns all nodes for target prediction. 
 
\subsection{Feature Nodes}

We present three approaches to designing the basis $B$ using Gaussian (Eq. \ref{eq:featurenodes}), Sigmoid (Eq. \ref{eq:sigmoid}), and GELU (Eq. \ref{eq:Gelu}) functions. Each function has two parameters $c_i$ and $\alpha_L$. These parameters are chosen to uniformly cover our alternative point of view of the data space. The parameter $c_i:= \dfrac{i D}{d}$ defines the position of the latent feature vectors by partitioning the interval $[0, D]$ into equally spaced $d$ elements, so moving $i$ from zero to $d$. The parameter $\alpha_L:= a + \frac{(L-1) (b-a)}{n}$ governs the feature node groups through a linear progression from the number $a$ to the number $b$ across the $n$ groups, thus moving $L$ from $1$ to $n$. The values of $a$ and $b$ are specified for each type of basis, but their definitions are independent of the task or the data. In terms of notation, $i \in \{1, \ldots, d\}$ denotes the basis index and $L \in \{1, \ldots, n\}$ specifies the group of feature nodes.

In SBLS, the latent space dimensionality $d$ is designed to play an additional interpretative role, representing the number of distinct patterns in the data per group. This promotes the specialization of each node in capturing the unique characteristics of the data. Unlike in the classic BLS framework, where the feature node groups represent repeated realizations of the same distribution, the feature node groups $n$ in SBLS control the spread of patterns across the data space. This allows for a progression from a sparse latent representation, where only a few data features are actively used, to dense latent representations, where the most data features are used. Therefore, SBLS uses the broad approach in BLS to uniformly cover a range of patterns but at the same time enhances diversity in the representations.

Additionally, we introduce a term $\epsilon \sim \mathcal{N}(0, \sigma_\epsilon^2)$, representing additive white noise with zero mean and low variance. Further details on $\epsilon$ are provided in Sec. \ref{break}.

In the following subsections, we are going to formally define the basis and the feature nodes.

\subsubsection{Gaussian Basis}

The Gaussian basis is presented in Eq. \ref{eq:gaussian} following the prior formulation in Eq. \ref{eq:featurenodeasbasis}:

\begin{equation}
   Z^L_i = g\left( \boldsymbol{x} (\phi_i^L + \epsilon) \right); \quad  \phi^L_{i}[j]= \frac{1}{\sqrt{2\pi \sigma_L^2}} e^{-\frac{(j - c_i)^2}{2\sigma_L^2}},
    \label{eq:gaussian}
\end{equation}

\noindent where $g$ is the activation function and $j$ represents the dimension being evaluated, so $j \in \{1, \ldots, D\}$. The Gaussian basis function $\phi$ is centered at $c_i$ and has variance $\sigma_L^2 = D \alpha_L$. In the definition of $\alpha_L$, we set $a = 0.01$ and $b = 0.1$. 

\begin{figure}[ht]
    \centering
    \includegraphics[height= 4.5 cm,width=13.5 cm]{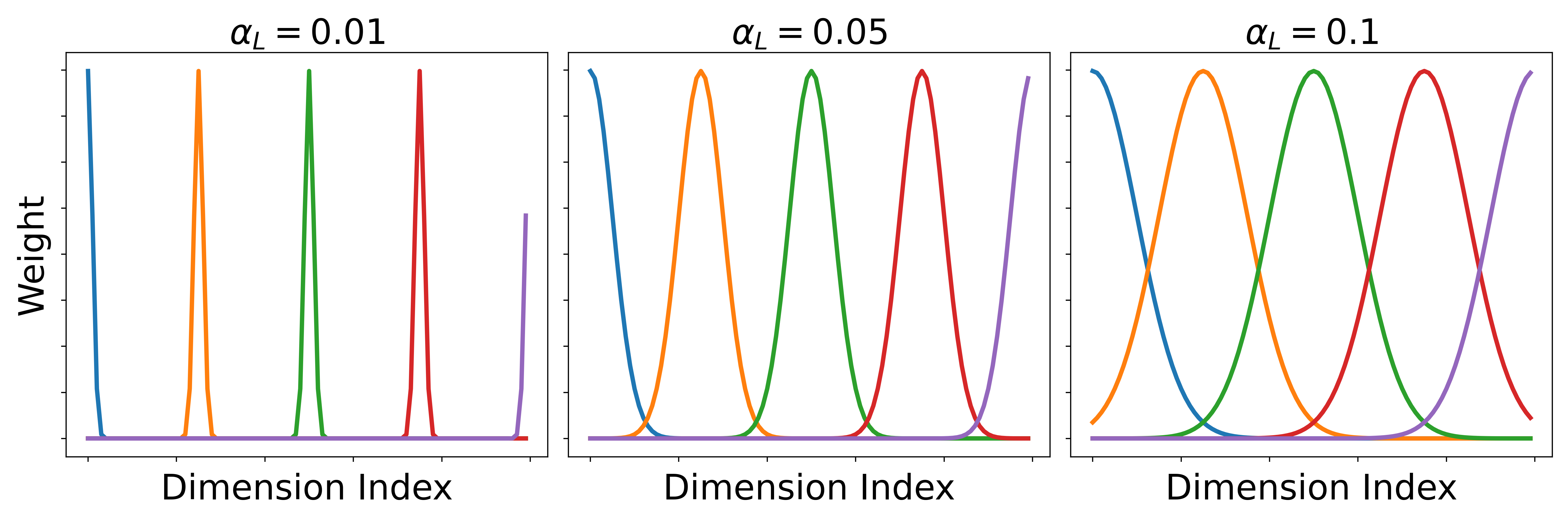}
    \caption{Structured feature generation through Gaussian basis.}
    \label{fig:gaussianbasis}
\end{figure}

This basis is straightforward to interpret visually. Fig. \ref{fig:gaussianbasis} shows the Gaussian basis functions for different values of $\alpha_L$. In the left plot, where $\alpha_L = 0.01$, only a few basis functions are active with narrow peaks, representing selective patterns. In the middle plot, with $\alpha_L = 0.05$, the basis functions are broader, activating approximately half of the features. In the right plot, $\alpha_L = 0.1$ results in wide and more overlapping basis functions, indicating that almost all features contribute in different patterns. In this example, the latent dimension is $d = 5$, resulting in five curves in each group. Note that if $d$ is higher, then we promote the specialization of each node among distinct data features. 

\subsubsection{Sigmoid Basis}

For the Sigmoid basis, $c_i$ controls the position of the central point, while $\alpha_L$ determines the slope. Thus, $c_i$ specifies the data feature that receives the greater focus, while $\alpha_L$ adjusts the saturation at zero or the sparsity effect and also the saturation at one or the activation effect.

\begin{equation}
    Z^L_i = g\left( \boldsymbol{x} (\sigma_i^L + \epsilon) \right); \quad \sigma^L_{i}[j] =\frac{1}{1 + e^{-\alpha_L (j - c_i)}}.
    \label{eq:sigmoid}
\end{equation}

\begin{figure}[ht]
        \centering
        \includegraphics[height= 4.5 cm,width=13.5 cm]{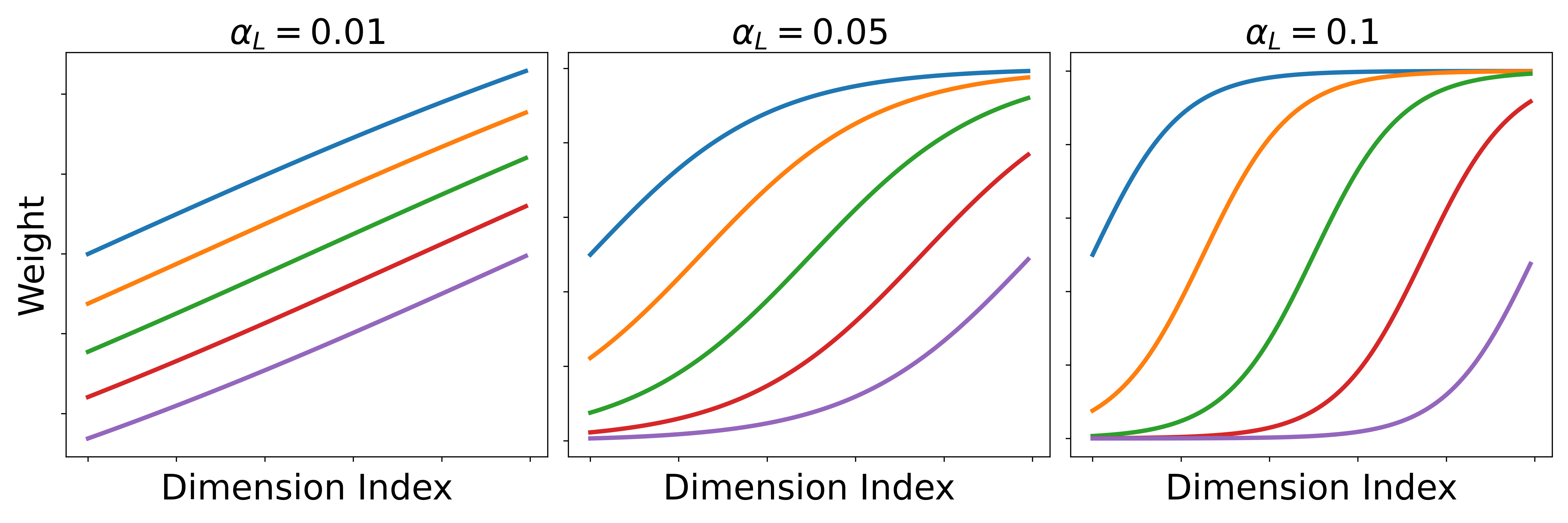}
        \caption{Structured feature generation through Sigmoid basis.}
        \label{fig:sigmoidbasis}
\end{figure}

In the definition of $\alpha_L$, we set $a=0.1$ and $b=0.9$. See examples of this basis in Fig. \ref{fig:sigmoidbasis}. 

\subsubsection{Gelu Basis}

In the case of the Gelu curve \cite{gelu}, $c_i$ determines the inflection point of the linear increase, and $\alpha_L$ the curvature before the inflection point. 

\begin{equation}
    Z^L_i = g\left( \boldsymbol{x} (Gelu_i^L + \epsilon) \right),
    \label{eq:Gelu}
\end{equation}

\noindent where the function $Gelu$ can be determined by: $Gelu^L_{i}[j] = 0.5 \alpha_L(x-c_i) \{1 + 
    \tanh(\sqrt{\frac{2}{\pi}} \xi)\}$, with $\xi=\alpha_L(x-c_i) + 0.044715  ( \alpha_L(x-c_i) )^3$. 
    
\begin{figure}[ht]
                \centering
        \includegraphics[height= 4.5 cm,width=13.5 cm]{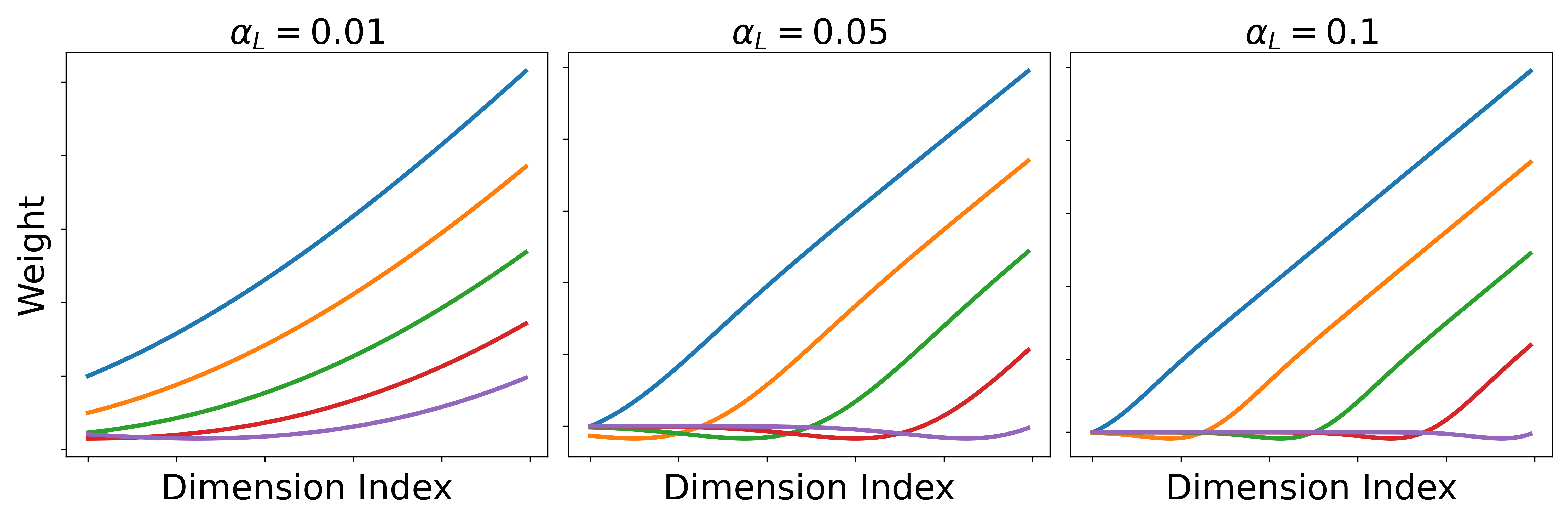}
    \caption{Structured feature generation through Gelu basis.}
    \label{fig:Gelubasis}
\end{figure}

In the case of the $\alpha_L$ parameters, we set $a=0.01$ and $b=0.1$. See examples of these curves in Fig. \ref{fig:Gelubasis}.

An implementation detail: for Sigmoid and Gelu, we evaluate the basis $d/2$ times and the other half in the symmetric version. In this way, we do not promote only the last data features, but also the first ones. Note that in the Gaussian case, this is not necessary because of its symmetry.  

\begin{figure}[ht]
    \centering
    \includegraphics[height= 3.5 cm,width=11 cm]{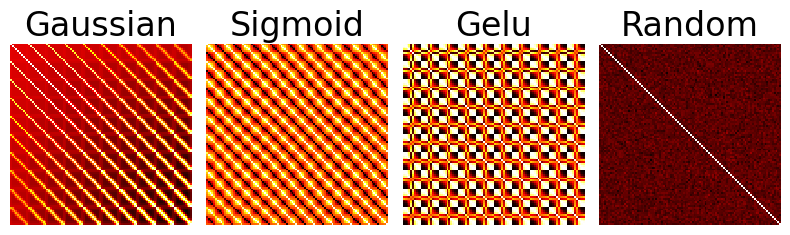}
    \caption{Correlations generated among feature nodes.}
    \label{fig:correlationf}
\end{figure}

Finally, we get a group of feature nodes doing $Z_L=[Z^L_1|...,Z^L_d]$, and the feature node groups with $Z^n \equiv\left[Z_1, \ldots, Z_n\right]$. To conclude this process of feature node generation, we can observe the difference through the visualization of the induced patterns of each basis. We used the correlation matrix of the generated feature nodes for each basis. As shown in Fig. \ref{fig:correlationf}, our approach introduces correlations that deviate from the uncorrelated structure generated under the assumption of i.i.d. in the classic BLS framework.

\subsection{Enhanced Nodes}

\begin{figure}[h!]
        \centering
        \includegraphics[height= 4.5 cm,width=12 cm]{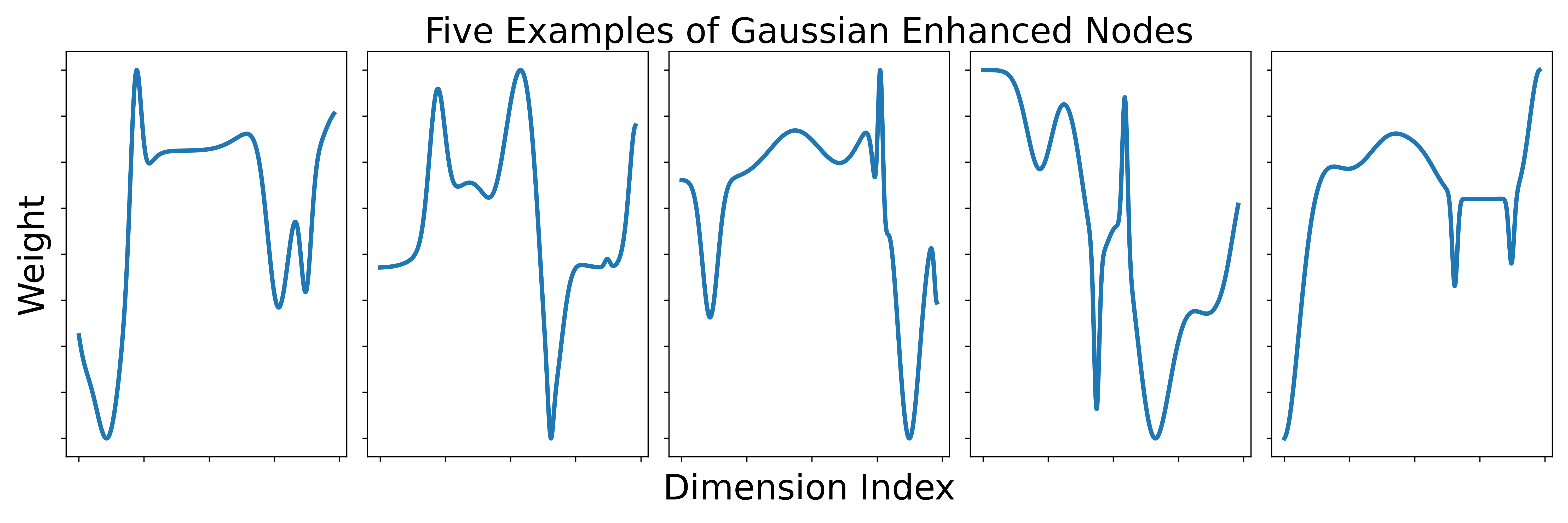}
        \caption{Examples of enhanced nodes combining Gaussian basis.}
        \label{fig:hgaussian}
\end{figure}

\begin{figure}[h!]
        \centering
        \includegraphics[height= 4.5 cm,width=12 cm]{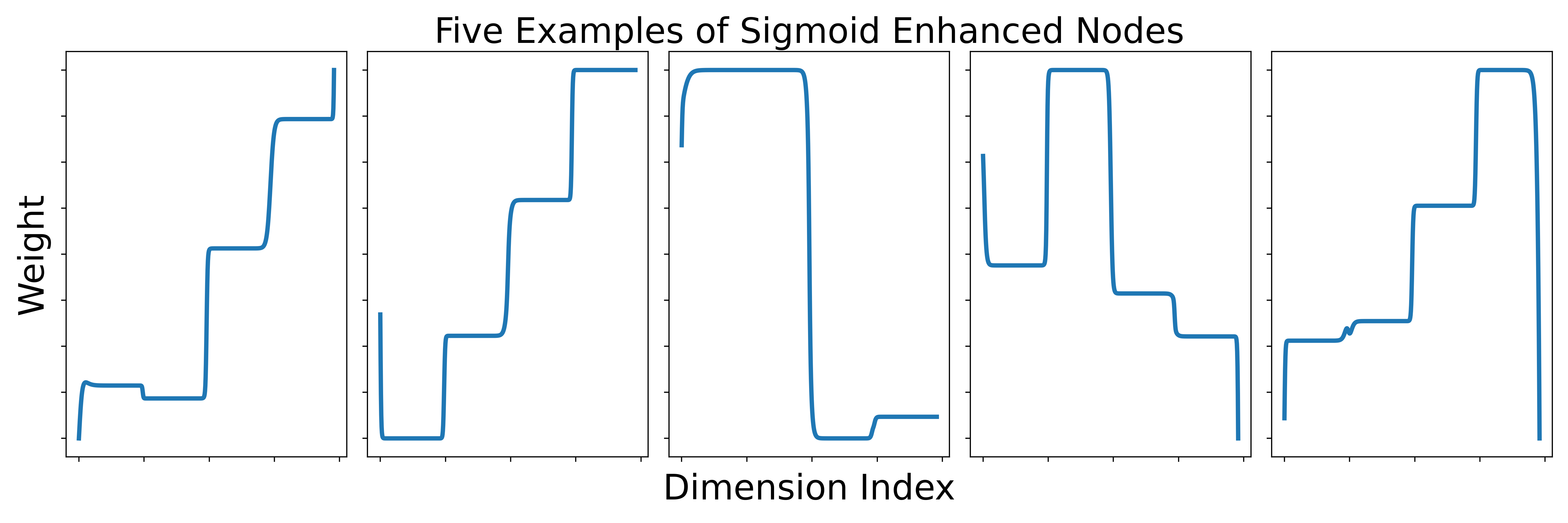}
        \caption{Examples of enhanced nodes combining Sigmoid basis.}
        \label{fig:hsigmoid}
\end{figure}

\begin{figure}[h!]
                \centering
        \includegraphics[height= 4.5 cm,width=12 cm]{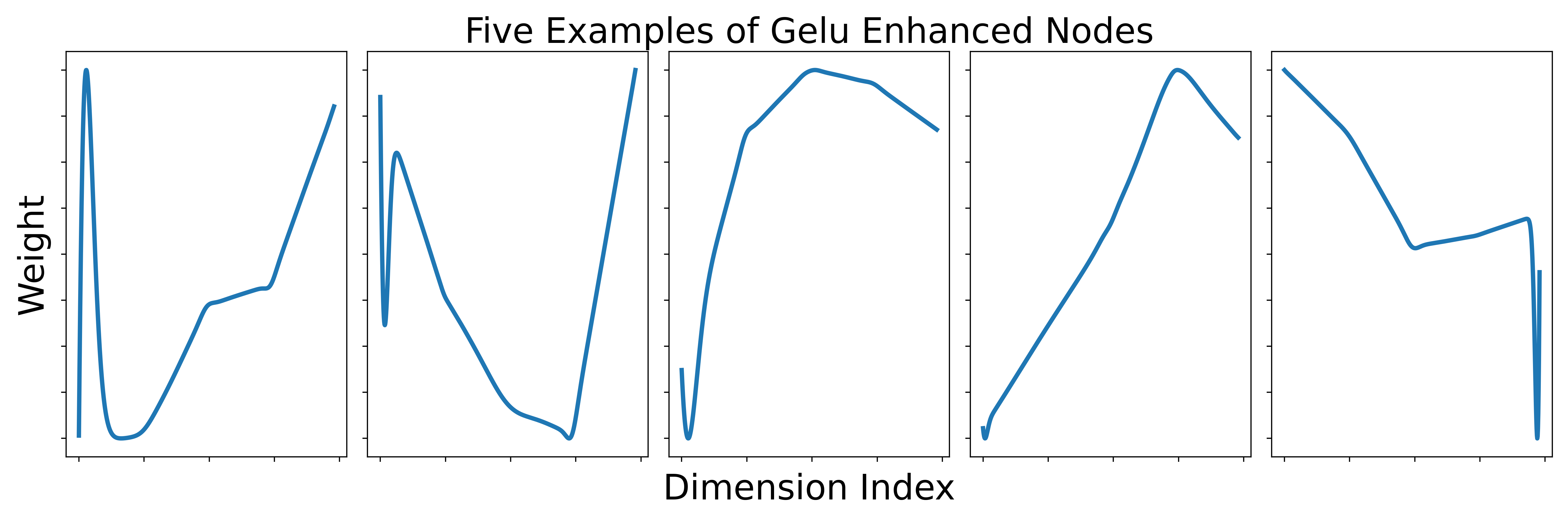}
    \caption{Examples of enhanced nodes combining Gelu basis.}
    \label{fig:hGelu}
\end{figure}

Similarly to classic BLS, an enhancement layer is employed to capture nonlinear relationships within the data. In our proposal, this layer combines a random subset of feature nodes using random weights and applies a nonlinear activation function. Equivalently, we randomly combine the $d$ basis, and then apply the nonlinearity. Mathematically, an enhanced node is written as:

\begin{equation} \label{eq:mixbases}
    H_{i}^L = g\left( \boldsymbol{x} (\sum^d_{k=1} w_{r_k} \cdot \mathbbm{1}_{f}(k) + \epsilon) \right),
\end{equation}

\noindent where $i \in \{1,...,d\}$ and $L \in \{1,...,m\}$. In this expression, $w_{r_k} \in \mathbb{R}^D$ are random i.i.d. weights, $ \cdot$ denotes an element-wise multiplication, and $\mathbbm{1}_{f}(k)$ denotes the randomly chosen one basis used for feature nodes. Depending on the selected basis, $f$ can be $\phi, \sigma,$ or $Gelu$. We provide the visualization of five examples of enhanced nodes $B_{h_i}^L$ in Figures \ref{fig:hgaussian}, \ref{fig:hsigmoid}, and \ref{fig:hGelu} for Gaussian, Sigmoid, and Gelu, respectively.

\begin{figure}[h!]
    \centering
    \includegraphics[height= 3.5 cm,width=11 cm]{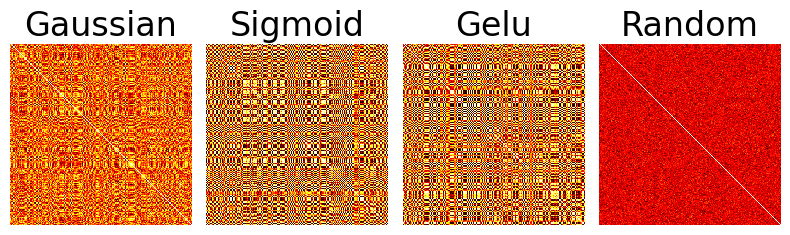}
    \caption{ Correlations generated among enhanced nodes. }
    \label{fig:correlationh}
\end{figure}

Consequently, an enhanced node group is $H_L=[H^L_1|,...|H^L_d]$, and all groups is $H^m = \left[  H_1, \ldots, H_m\right]$. Similarly, we can look at the correlation matrix of this generation, and we observe that we induced correlations ( see Fig. \ref{fig:correlationh}). A diverse, uncorrelated set of features provides complementary information that improves model stability, conditioning, and generalization. Facilitates optimization by avoiding redundant signals, enabling the model to learn more efficiently and make better use of its capacity \cite{10814649, 10736955}.

Finally, our outputs form $Z^n$ and $H^m$, which are concatenated to define $A$, and fed into the linear learning of BLS, which guarantees a unique solution and stable convergence \cite{rao1972generalized}. The SBLS procedure is shown in Algorithm \ref{alg:sbls}. 

Our structured feature generation introduces a minor additional computational cost compared to BLS. This extra cost scales linearly with the number of nodes and can be efficiently parallelized. More importantly, this step is performed only once before training and does not affect the dominant computational burden, which lies in computing the pseudo inverse of $A$, which requires \(O((n+m)^3)\) with a basic approach. 


\begin{algorithm}[ht]
\caption{Structured BLS (SBLS) algorithm.}
\textbf{Input:} Data matrix $\mathbf{X}$. Output matrix $\mathbf{Y}$. Number of feature nodes $n$, latent dimension $d$, number of enhancement nodes $m$, and a basis. \textbf{Output:} Output weight matrix $\hat{W}$.
\begin{algorithmic}[1]
\STATE Calculate each feature node with Eq. \ref{eq:gaussian}, \ref{eq:sigmoid}, or \ref{eq:Gelu}.
\STATE Define each feature node group $Z_L$.
\STATE Concatenate all feature node groups in $Z^n$.
\STATE Mix bases to construct enhancement nodes with Eq. \ref{eq:mixbases}. 
\STATE Define each feature node group $H_L$.
\STATE Concatenate all enhanced nodes groups in $H^m$.
\STATE Concatenate feature and enhancement node groups to define $A = [Z^n | H^m]$.
\STATE Apply linear learning  with Eq. \ref{eq:linearlearning}.
\STATE \textbf{return} $\hat{W}$
\end{algorithmic}
\label{alg:sbls}
\end{algorithm}


\section{Approximation Analysis}\label{sec:uni}

In this section, we are going to present the universal approximation capability of SBLS. Intuitively, this property is possible given our stochastic choice of random basis. To approximate a function $f$ using $\hat{f}$ (representing a SBLS network), we aim to minimize the metric $\rho$ between these functions. Consider this metric over a compact set $K$:

\begin{equation}\label{eq:rho}
\rho_{K}(f, \hat{f} ; \mu)= \sqrt{\EX_{\mu}\left[ \int_K \left(f(x)- \hat{f}(x) \right)^2 dx  \right]  },
\end{equation}
where $\mu$ is the probability measure of the random weights in SBLS.

The following theorem ensures that SBLS can approximate any continuous function, given a sufficient number of nodes in the architecture.

\begin{theorem}
    For any continuous function $f \in C([0,1]^d)$ and any compact set $K \in [0,1]^d$ with $d$ an integer, there exists a sequence of SBLS networks $\{ \hat{f}_{n,m}\}$ with a probability measure $\mu$ induced by the SBLS construction, such that: 
\begin{equation}\label{eq:limit_final}
    \lim_{n,m \to \infty} \rho_{K}(f, \hat{f}_{n,m}; \mu) = 0.
\end{equation}

\end{theorem}

The proof can be found in \ref{sec:proof}. This universal approximation property is inherited from BLS. However, the SBLS approximation results from a reparameterization of the Monte Carlo estimation, similar to variance reduction methods. In fact, SBLS defines a weight generation scheme that produces a space-filling probability distribution. For example, each random weight $w_ij$ of a neuron is defined by $b_{ij}+\epsilon \sim N(b_{ij},1)$, where $b_{ij}$ represents the real-valued basis. Hence, in a broad sense, the Law of Large Numbers guarantees that our collection of random features simulates a collection of unknown features. Consequently, when we consider an infinite number of nodes, the Monte Carlo approximation (Eq. \ref{eq:mc}) converges to the integral form of the desired function (Eq. \ref{eq:integral_form}).

Further investigation into variance reduction, generalization complexity, and the convergence rate is a direction for future research.

\section{Experimental Setup}\label{secex}

\subsection{Datasets}\label{sec:data}

SBLS has been evaluated on a variety of tasks in both classification and regression tasks. 

For classification, we used the MNIST dataset \cite{mnist} of handwritten digit images (28x28 pixels), Coil100 \cite{coil100}, a real-time 3D object recognition dataset with 100 distinct objects (32x32 pixels) and Isolet \cite{isolet}, which involves the recognition of spoken letters of isolated English alphabet letters.

For regression, we used the Abalone dataset \cite{abalone} to predict the age of abalones based on physical measurements, the Weather Izmir dataset \cite{wizmir}, where the goal is to forecast the mean temperature over three years, and the Boston Housing dataset \cite{housing}, which aims to predict the median value of owner-occupied homes using various socioeconomic and environmental factors.

We further evaluate our method on three biological high-dimensional datasets (Sec. \ref{sec:highdim}). The Arcene dataset \cite{arcene_167}  classifies cancer versus normal patterns from mass-spectrometric data, with features representing the abundance of proteins in human sera. The P53 dataset \cite{P53} predicts mutant p53 transcriptional activity (active vs. inactive) based on features from biophysical simulations. Finally, the GenExp dataset \cite{genexp} classifies acute myeloid leukemia and acute lymphoblastic leukemia patients based on gene expression monitoring via DNA microarrays.

Statistics for these datasets are provided in Tab. \ref{tab:stats}, taking into account previous train/test partitions \cite{feng2018fuzzy,residual, universal}.

\begin{table}[ht]
 \centering
 \scalebox{0.8}{
\begin{tabular}{llcc}
    \hline
    \textbf{Classification} & Train & Test & Features (\# classes) \\
    \hline
    MNIST & 60,000 & 10,000 & 784 (10) \\
    Coil100 & 5,000 & 2,000 & 1,024 (100) \\
    Isolet & 1,092 & 468 & 617 (26) \\
    \hline
    \textbf{High-dimensional Biological Classification} & & & \\
    \hline
    Arcene & 80 & 20 & 10,000 (2)\\
    GeneExp & 38 & 34 & 7,129 (2) \\
    P53 & 362 & 91 & 5,408 (2) \\
    \hline
    \textbf{Regression} & Train & Test & Features\\
    \hline
    Abalone & 2,784 & 1,393 & 8 \\
    Weather Izmir & 974 & 487 & 9 \\
    Housing & 337 & 169 & 13 \\
    \hline
\end{tabular}}
\caption{Dataset statistics \label{tab:stats}}

\end{table}

\subsection{Implementation Details} \label{sec:im_details}

We compared our SBLS, in its three variants (Gaussian, Sigmoid, and Gelu), with popular methods used for classification or regression problems, such as SVM \cite{SVM}, LSSVM \cite{LSSVM}, D\&BLS \cite{residual}, RF \cite{RF}, Ridge \cite{ridge}, MLP \cite{mlp}), and TabM \cite{tabM}. The primary comparison is with the classic BLS \cite{blsmethod} (also referred to as the random method). \ref{sec:methods} reports further details. 

We report the mean and standard deviation of ten runs for each experiment. In addition, we show the p-value associated with a Wilcoxon signed rank test \cite{test}. Sigmoid activation is used as the nonlinearity in the enhanced nodes \cite{blsmethod}. 

We denote the system parameters as $(d; n; m; \lambda)$, where $d$ is the dimensionality of the latent space, or in terms of our proposal, the quantity of curves per group, $n$ is the number of feature node groups, $m$ the enhanced node groups, and $\lambda$ is the regularization term in the optimization problem. Previous works have used nearly unregularized models ($\lambda=2^{-30}$) \cite{residual,maximumCorrentropy,universal}; instead, we selected the best regularized model from the grid $[10^{-8}, 10^{-5},10^{-2}]$ for classification tasks and $[10^{-5},10^{-4},10^{-3}]$ for regression tasks. 

For the MNIST dataset, we consider the optimal architecture for BLS \cite{blsmethod} of $(10; 1,000;10,000; 10^{-8})$. For Coil100, Isolet, Abalone, Weather Izmir, and Housing datasets, we considered approximately the optimal architecture found for BLS \cite{residual}: $(14; 12;315; 10^{-5})$, $(16; 14;26; 10^{-2})$, $(6; 5;7; 10^{-4})$, $(4;3;22; 10^{-4})$, $(6;5;9; 10^{-3})$, respectively.

\section{Experiments}

This section provides a comprehensive empirical evaluation of our proposed Structured Broad Learning System (SBLS). We compare its performance against a range of baselines across various tasks and datasets, showcasing its superior capabilities and distinctive advantages.

We begin with a quantitative assessment of performance (Sec. \ref{sec:per}) and efficiency (Sec. \ref{sec:eff}), demonstrating that SBLS achieves competitive results while being significantly faster to train. Next, we validate the model's ability to generate meaningful low-dimensional latent spaces in a biological high-dimensional data classification experiment (Sec. \ref{sec:highdim}).

To gain a deeper understanding of our design, we present a detailed ablation study on the mechanism that prevents co-adaptation (Sec. \ref{break}). Following this, we explore the model's interpretability (Sec. \ref{sec:int}), revealing that SBLS learns more coherent and meaningful patterns. We also quantify its robustness, confirming its resilience to noise and consistent performance in noisy conditions (Sec. \ref{sec:robus}).

Finally, we showcase how SBLS can incorporate prior knowledge to improve generalization (Sec. \ref{sec:prior}). We also confirm its compatibility with incremental learning, highlighting its potential for systems that require continuous updates (Sec. \ref{sec:inc}).

\subsection{Performance} \label{sec:per}

\begin{figure}[ht]
    \centering
    \includegraphics[height= 6.5 cm,width=13.5 cm]{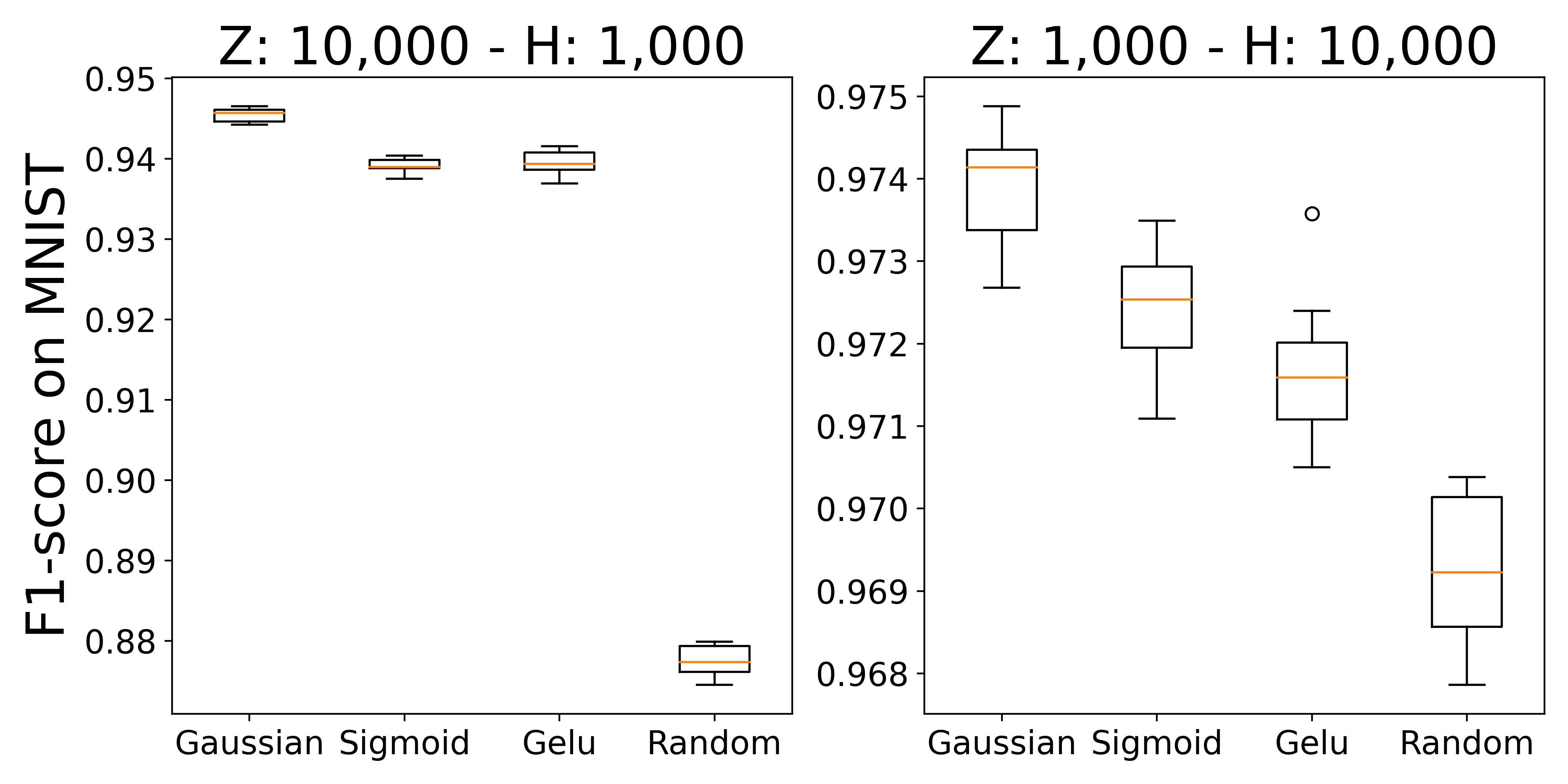}
    \caption{Performance on MNIST was evaluated to compare two architectural alternatives based on the number of feature (Z) and enhanced nodes (H).}
    \label{fig:mnistresults}
\end{figure}

A basic decision behind BLS is the relationship between the number of feature nodes and the enhanced nodes. Following the literature around the classic BLS, we also recommend more enhanced than feature nodes. Using MNIST as a reference, Fig. \ref{fig:mnistresults} compares two symmetric scenarios of the number of nodes, where we observed better results with one order of magnitude higher of enhanced nodes instead of feature nodes. Notably, in both scenarios, we outperform the classic random method; in particular, larger differences are achieved when we have more feature nodes. This phenomenon highlights the relevance of designing meaningful patterns in feature nodes.

Tab. \ref{table:activation_results} presents all the results between SBLS and BLS. We highlight the methods that significantly improve the random baseline. The equal symbol denotes that the hypothesis of difference results with respect to the random method is rejected. For classification, all SBLS variants significantly improve performance compared to BLS, indicating the effectiveness of the structured and controlled exploration of latent representations. The most effective method is with the Gaussian basis, probably taking advantage of local and smooth patterns among consecutive data features. For regression, Sigmoid or Gelu is the most effective method, probably prioritizing patterns among more data features, since these bases have accumulative behaviors of the activated data features.

The results in the Tab. \ref{table:benchmarks} demonstrate the superior or competitive performance of the proposed SBLS method with other popular methods in multiple classification and regression tasks. According to the methodology presented by \cite{residual}, the results of ten classification experiments are reported using the mean and standard deviation as statistical descriptors. However, for the ten regression experiments, only the best results are communicated. 

For classification, SBLS achieves the highest mean F1-score on MNIST. SBLS obtains better performance than $D\&BLS$. Moreover, in Sec. \ref{sec:prior}, we show how to design a basis to even improve our Gaussian results more. In the other two datasets, SBLS also performs competitively with respect to $D\&BLS$. These results indicate that SBLS outperforms traditional models such as SVM, LSSVM, RF, Ridge, and MLP. Furthermore, it is important to consider that the residual learning strategy of $D\&BLS$ acts on a BLS system, so we could apply that technique over any SBLS. TabM generally outperforms SBLS in classification tasks. Nonetheless, as detailed in the next subsection, achieving these improvements requires advanced hardware and significantly more training time.

Similarly, in regression tasks, SBLS achieves the lowest RMSE for Abalone and Weather Izmir, tied to BLS in the former. For the Housing dataset, SBLS outperforms BLS, Ridge, and MLP, but falls behind the other methods. Therefore, to obtain improved results, it is probably essential to iterate on the residuals using an ensemble or kernel technique. Notably, our method surpassed TabM, achieving the best results on Weather Izmir. Compared to other improvements in BLS in the literature, we achieved outstanding results. For example, for the Abalone dataset, we also achieved better results than other previous methods such as $D\&BLS$, $BLS^*: 0.0754$ \cite{universal} a BLS with an optimized architecture, and $Fuzzy-BLS: 0.0745 \pm 0.0011$ \cite{feng2018fuzzy}. In the case of the Weather Izmir dataset, we achieved better results than $D\&BLS$, $BLS^*: 0.0188$ \cite{universal}, and $C-BLS: 0.0200 \pm 0.0005$ a reformulation of the optimization of BLS \cite{maximumCorrentropy}. For the Housing dataset, where we found more variations, \cite{universal} informs a state-of-the-art result with $BLS^*: 0.0751$.

\begin{table}[ht]
\centering
\scalebox{0.7}{
\begin{tabular}{|c|c|c|c|}
\hline
Classification & Method & F1-score & P-value \\ \hline

\multirow{4}{*}{MNIST} & \textbf{Gaussian}  & 97.39  $\pm$  0.07 & 0.002\\
 & \textbf{Sigmoid}   & 97.24  $\pm$  0.07 &  0.002 \\ 
 & \textbf{Gelu}      & 97.17  $\pm$  0.08 & 0.002  \\
 & Random    & 96.93  $\pm$  0.09 &   \\  \hline

 \multirow{4}{*}{Coil100} & \textbf{Gaussian}  & 97.68  $\pm$  0.14 & 0.002 \\
 & \textbf{Sigmoid}   & 95.99  $\pm$  0.18 & 0.002 \\ 
 & \textbf{Gelu}      & 94.89  $\pm$  0.23 & 0.002  \\
 & Random    & 93.06  $\pm$  0.43 &   \\  \hline

\multirow{4}{*}{Isolet} & \textbf{Gaussian}  & 94.19  $\pm$  0.35 & 0.002 \\
 & \textbf{Sigmoid}   & 94.07  $\pm$  0.23 & 0.002  \\ 
 & \textbf{Gelu}      & 93.99  $\pm$  0.33 & 0.010 \\
 & Random    & 93.12  $\pm$  0.63 &   \\  \hline

Regression & Method & RMSE & P-value \\ \hline

 \multirow{4}{*}{Abalone} & Gaussian  & 0.0714  $\pm$   0.0002  & = \\ 
 & \textbf{Sigmoid}   & 0.0708  $\pm$   0.0002  & 0.014 \\ 
 & Gelu      & 0.0711  $\pm$   0.0003 & = \\ 
 & Random    & 0.0714  $\pm$   0.0005 &   \\  \hline

  \multirow{4}{*}{Weather Izmir} & Gaussian  &  0.0216  $\pm$  0.0043 & = \\ 
 & \textbf{Sigmoid}   &  0.0188  $\pm$  0.0004  & 0.014 \\ 
 & Gelu      & 0.0202  $\pm$  0.0022 & = \\ 
 & Random    & 0.0203  $\pm$  0.0022 &   \\  \hline

\multirow{4}{*}{Housing} & \textbf{Gaussian}  &  0.1069 $\pm$ 0.0096 & 0.049 \\ 
 & \textbf{Sigmoid}   & 0.1018 $\pm$ 0.0028 & 0.020 \\ 
 & \textbf{Gelu}      & 0.1054 $\pm$ 0.0018 & 0.004 \\ 
 & Random    & 0.1173 $\pm$ 0.0121 &   \\  \hline

\end{tabular}
}
\caption{Performance results of the three proposed SBLS variants and the classic BLS on classification and regression tasks. \label{table:activation_results}}
\end{table}

\begin{table}[ht]
\centering
\resizebox{\textwidth}{!}{%
\begin{tabular}{|l|ccc|ccc|}
\hline
\multicolumn{1}{|c|}{\textbf{Method}} & \multicolumn{3}{c|}{\textbf{Classification}} & \multicolumn{3}{c|}{\textbf{Regression}} \\ \cline{2-7} 
\multicolumn{1}{|c|}{} & \textbf{MNIST} & \textbf{Coil100} & \textbf{Isolet} & \textbf{Abalone} & \textbf{Weather Izmir} & \textbf{Housing} \\ \hline
SBLS   & \underline{97.39 $\pm$ 0.07} & 97.68 $\pm$ 0.14 & 94.19 $\pm$ 0.35 & \underline{0.0705} & \textbf{0.0180} & 0.0975 \\
BLS    & 96.93 $\pm$ 0.09          & 93.06 $\pm$ 0.43          & 93.12 $\pm$ 0.63          & 0.0705 & 0.0185 & 0.0999 \\
\hline
D\&BLS & 97.37 $\pm$ 0.08 & \textbf{99.02 $\pm$ 0.13} & \textbf{95.49 $\pm$ 0.29} & 0.0755          & 0.0189          & \textbf{0.0699} \\
SVM    & 94.32 $\pm$ 0.00          & 96.36 $\pm$ 0.00          & 89.32 $\pm$ 0.00          & 0.0786          & 0.0209          & 0.0826 \\
LSSVM  & 91.40 $\pm$ 0.00          & 95.05 $\pm$ 0.00          & 90.60 $\pm$ 0.00          & 0.0756          & 0.0191          & 0.0783 \\
RF     & 91.67 $\pm$ 0.09          & 84.58 $\pm$ 0.33          & 80.72 $\pm$ 0.67          & 0.0730          & 0.0217          & \underline{0.0755} \\
Ridge  & 73.18 $\pm$ 0.00          & 47.42 $\pm$ 0.00          & 83.63 $\pm$ 0.00          & 0.0739          & 0.0209          & 0.1070 \\
MLP    & 96.74 $\pm$ 0.17          & 89.27 $\pm$ 0.68          & 91.24 $\pm$ 0.68          & 0.0731          & 0.0298          & 0.1038 \\ 
TabM    &     \textbf{98.45 $\pm$ 0.05}      &    \underline{98.81 $\pm$ 0.11}      &     \underline{94.60 $\pm$ 0.35}     &    \textbf{0.0678}       &     \underline{0.0184}      &  0.0918 \\ \hline

\hline
\end{tabular}%
}
\caption{ Performance of several popular methods for classification (F1-score) and regression (best RMSE) problems. The best and second-best are in bold and underlined, respectively.
\label{table:benchmarks}}
\end{table}

\subsection{Efficiency}\label{sec:eff}

A key benefit of the proposed SBLS, as a randomized neural network, is its computational efficiency (described in \ref{sec:SBLS}).

As stated in the prior subsection, SBLS yields notably competitive outcomes. For example, although TabM demonstrates strong performance, SBLS reliably offers an excellent balance of accuracy and efficiency.

Tab. \ref{tab:training_times} compares the training times of key models. SBLS is the fastest, completing ten trainings in just 4.0 minutes on a standard CPU. This is more than 3.5 times faster than both RF and MLP. In particular, SBLS operates at a speed six times faster than TabM, which, in addition, requires specialized GPU hardware.

The ability of SBLS to deliver top-tier results using simple hardware makes it a more accessible, cost-effective, and sustainable solution. This significant advantage positions SBLS as a good candidate for applications that demand real-time processing or deployment in low-resource environments, such as edge computing devices, where computational power and energy consumption are critical constraints.

\begin{table}[ht]
\centering

\begin{tabular}{|l|c|c|}
\hline
\textbf{Method} & \textbf{10-TT [min]} & \textbf{Hardware} \\
\hline
SBLS / BLS        & 4.0  & CPU \\
RF            & 14.0 & CPU \\
MLP           & 14.7 & CPU \\
TabM          & 24.0 & GPU \\
\hline
\end{tabular}

\caption{ 10-TT denotes the sum of training time on MNIST (in minutes) during ten independent executions per model. CPU: Intel64 (4 cores / 8 threads, 16 GB RAM). GPU: Tesla T4 (15 GB VRAM). Tab. \ref{tab:basemodel} also demonstrates the efficient equivalence between SBLS and BLS.}\label{tab:training_times}
\end{table}

\subsection{High-dimensional Data} \label{sec:highdim}

This subsection assesses the capability of our proposal to manage high-dimensional biological data and effectively compress data features with our neural architectures.

The theoretical foundation for randomized latent feature spaces comes from the Johnson-Lindenstrauss lemma, which states that low-dimensional random projections can retain the geometric properties of the original data \cite{ghojogh2021johnson}. We hypothesize that using structured basis functions in SBLS leads to more discriminative feature mappings than those generated by i.i.d. random functions in BLS.

Our classification experiments involved three high-dimensional biological datasets (see Sec. \ref{sec:data}), which may require feature selection due to the challenges of utilizing iterative optimization methods like backpropagation in data-limited conditions.

Model performance was assessed using the F1-Score under varying degrees of architectural compression. We considered ten-dimensional latent vectors ($d=10$) and one hundred feature nodes ($n=100$). We adjusted the proportion of enhanced nodes compared to data dimensionality ($D$) from 0.1 to 1 in increments of 0.1. We tuned the regularization hyperparameter in the linear learning phase by five-fold cross-validation for each step across all methods. A value of 0.1 indicates a reduction in 90\% input dimensionality, with $m=(D- d\cdot n)/d$, resulting in a latent space of $0.9\cdot D$ dimensions to perform the linear learning phase. A value of 1 indicates that there is no reduction, meaning that the model creates enough enhanced nodes to match with $D$.

\begin{figure}[H]
    \centering
    \begin{minipage}{\linewidth}
        \centering
        \includegraphics[height=5cm, width=13cm]{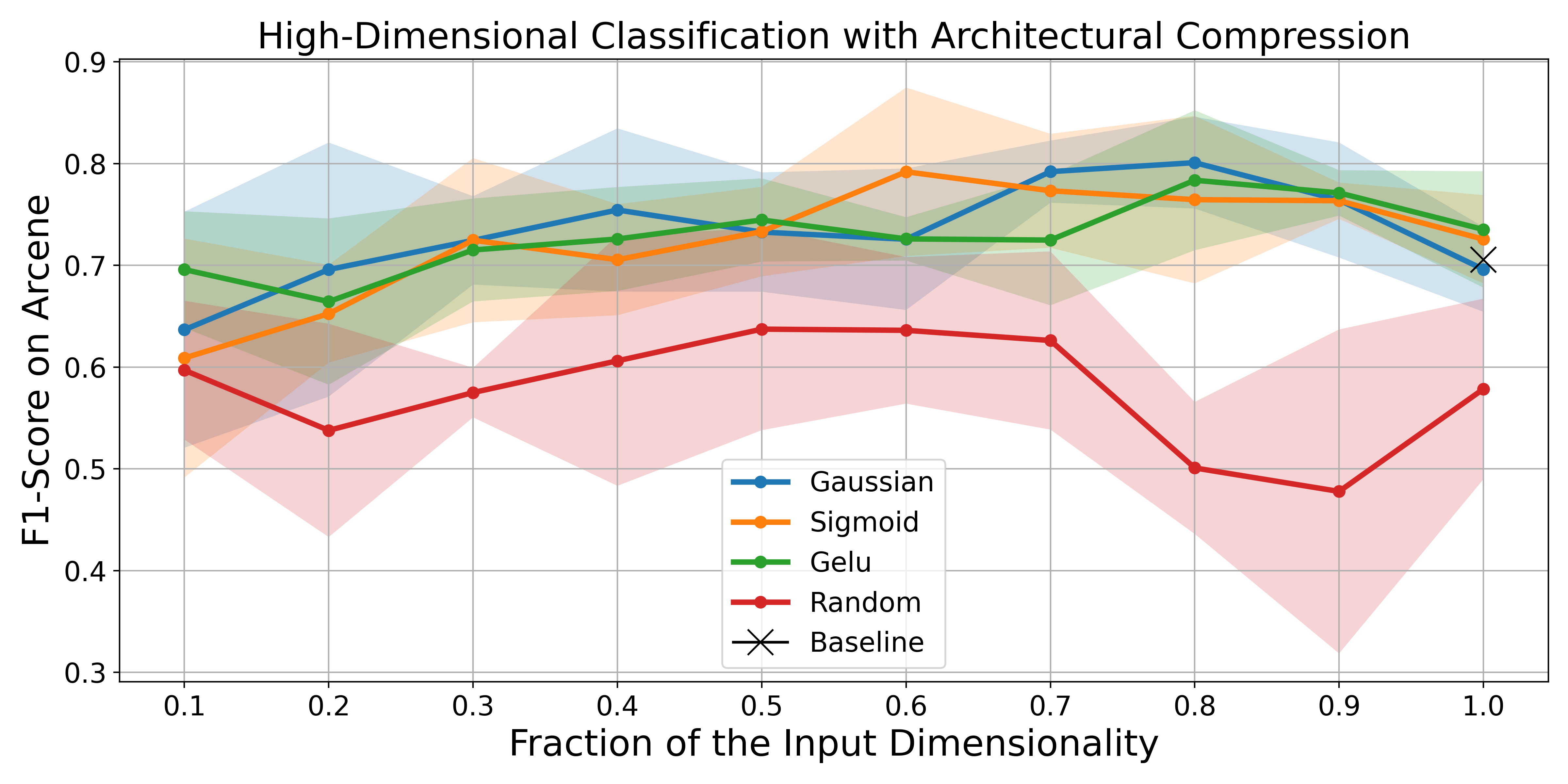}\\ a) Arcene
    \end{minipage}
    
    \vspace{0.5cm} 
         \begin{minipage}{\linewidth}
        \centering
            \includegraphics[height= 5 cm,width=13 cm]{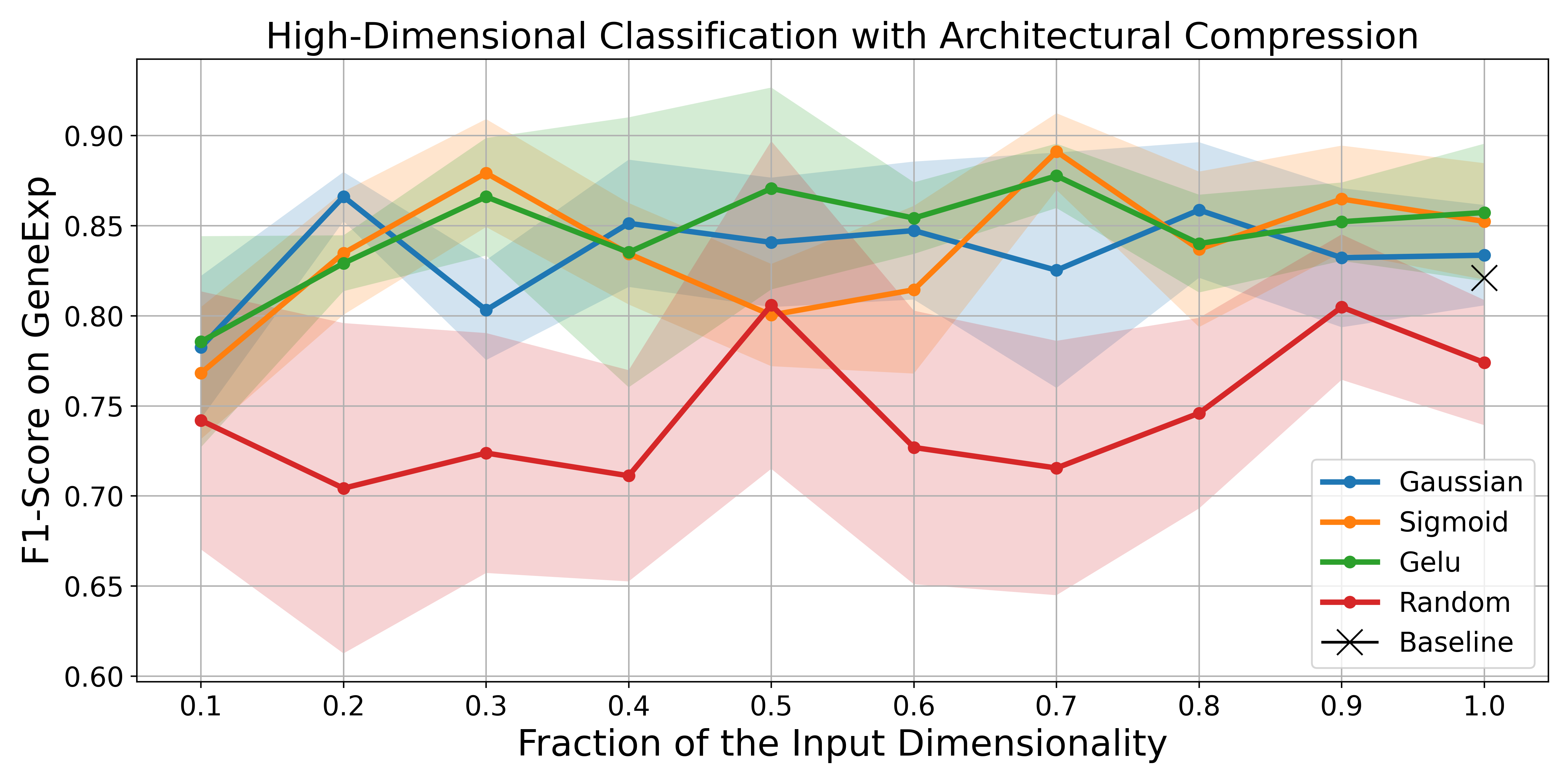}  \\ b) GeneExp
    \end{minipage}

    \vspace{0.5cm} 
    
    \begin{minipage}{\linewidth}
        \centering
        \includegraphics[height=5cm, width=13cm]{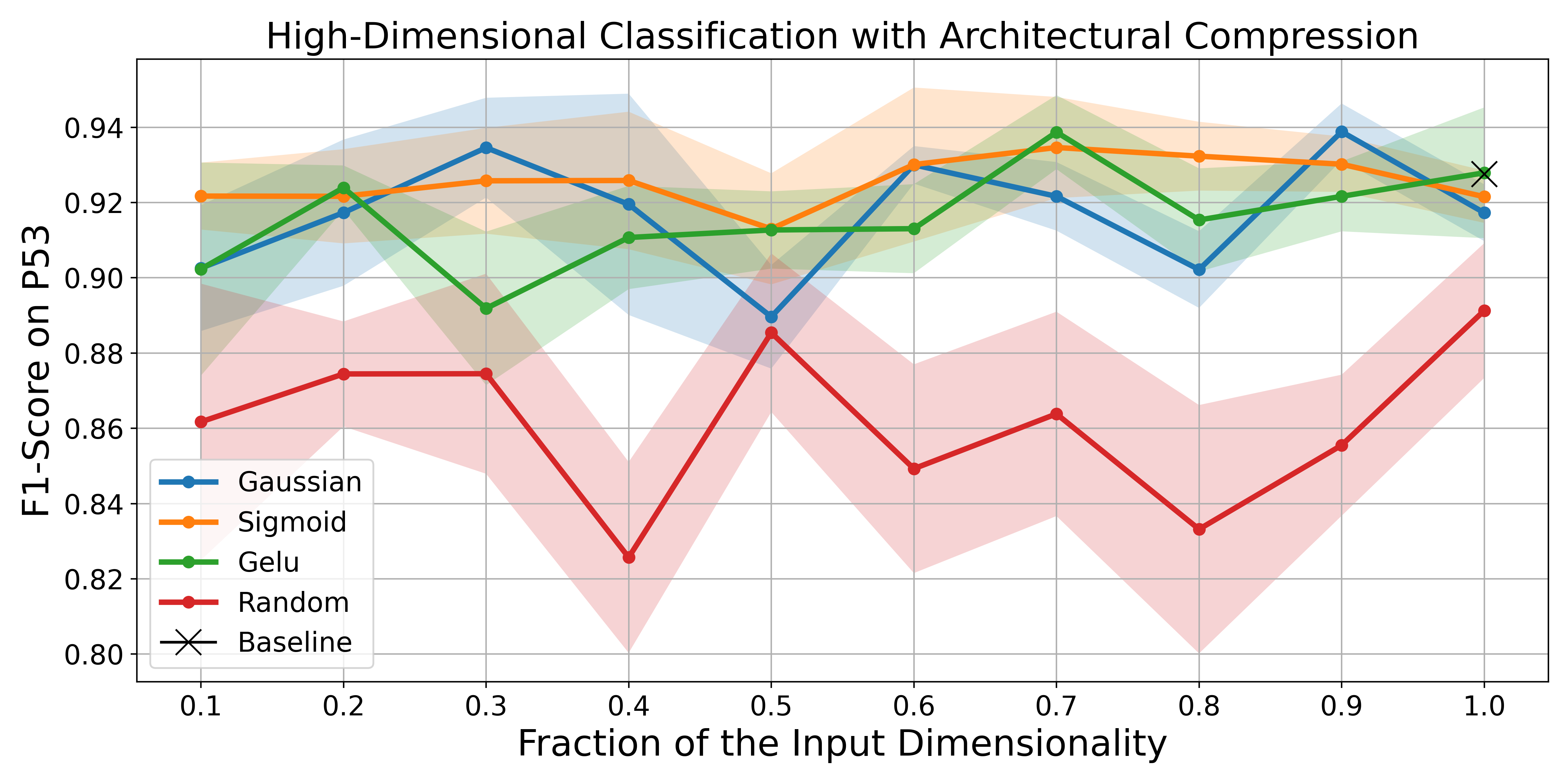}\\ c) P53
    \end{minipage} 
    \caption{ Evaluating binary classification performance on three high-dimensional biological datasets by reducing the latent space encoded by the methods.}
    \label{fig:highdim}
\end{figure}

The findings are shown in Fig. \ref{fig:highdim}, with the baselines representing the average performance of RF, Ridge, and MLP utilizing the complete data set. Across all three datasets and almost every level of compression, the models using Gaussian, Sigmoid, and Gelu bases outperform the Random baseline. The shaded regions in the plots, representing the standard deviation over multiple runs, indicate that this performance gain is significant, since the confidence intervals for the proposed methods usually lie above those of the random baseline. In particular, SBLS demonstrates more robustness and resilience to compression, maintaining competitive performance with high confidence even when the architecture is reduced to a small fraction of the data dimensionality. Additionally, SBLS displays greater practical effectiveness relative to the theoretical predictions made using the Johnson-Lindenstrauss lemma for BLS.

\subsection{Ablation: Avoid Co-adaptation}\label{break}

As prior research has shown \cite{universal}, different distributions of random neurons across architectures generally yield similar performance.
Moreover, in our proposed SBLS, the parameters of each basis are explicitly designed to uniformly cover all data features. Consequently, we do not conduct additional ablation studies on those aspects. However, empirical results indicate that a key aspect of SBLS is the addition of $\epsilon$ before computing the dot product between the curves and the data (see Equations \ref{eq:gaussian}, \ref{eq:sigmoid}, and \ref{eq:Gelu}). Since $\epsilon$ is centered at zero, it will often approach zero, so the key value is the variance of the noise $\sigma^2_\epsilon$. We observed that the optimum magnitude of the added variance is aligned with the scale of the mean value of the curves ($\sigma^2_\epsilon=1$ prior to scaling). Graphically, $\sigma^2_\epsilon=1$ indicates that the basis closely resembles the curve with slight additive noise. A practical example is shown in Fig. \ref{fig:disturbed} in \ref{sec:app_ablation}. Consequently, in practice, the neuron is designed to induce a bias toward a particular pattern, although with some flexibility to capture relationships with other data features.

\begin{figure}[H]
    \centering
    \includegraphics[height= 5 cm,width=10 cm]{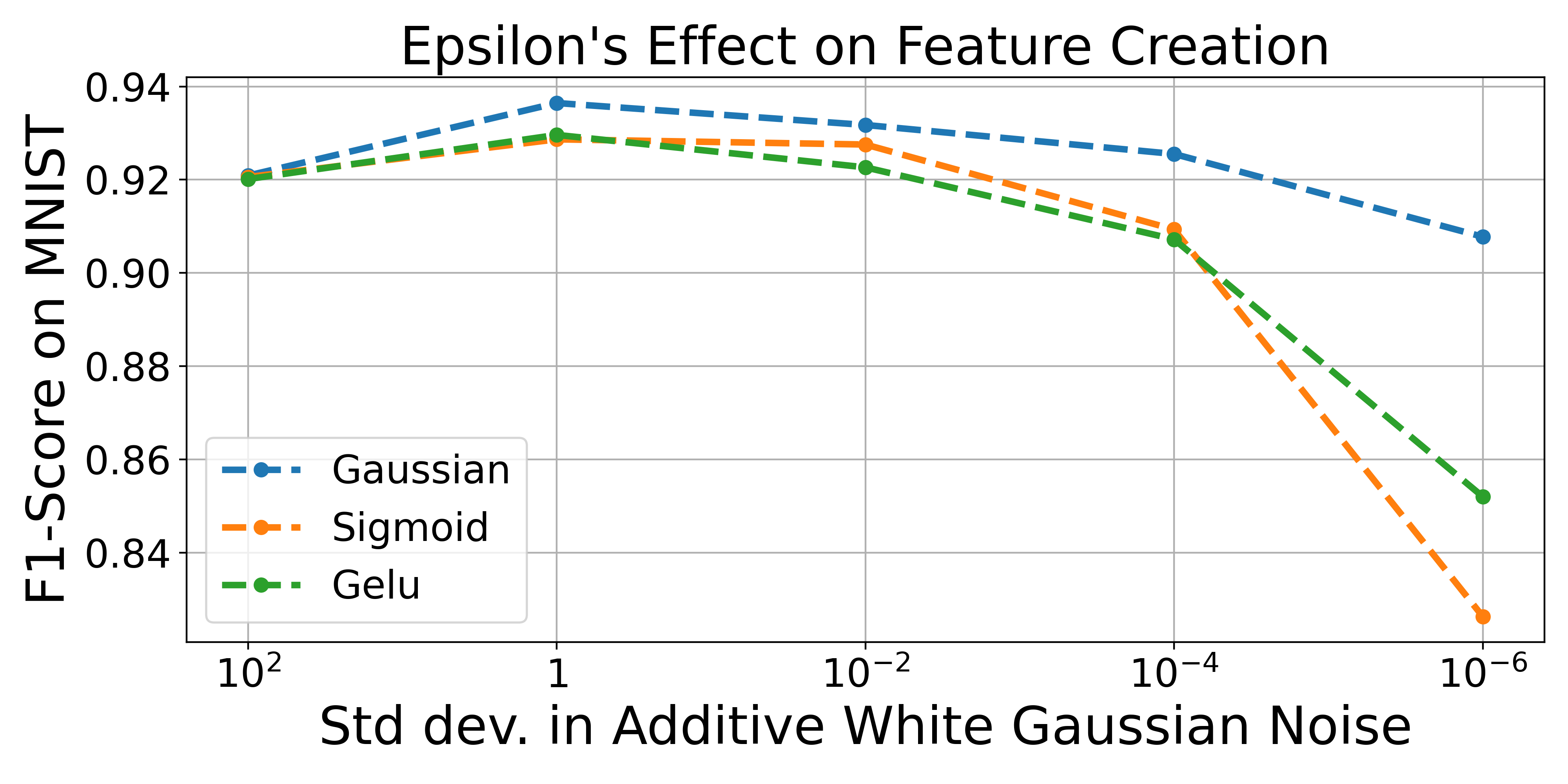}
        \caption{ Ablation study on the performance results varying additive noise $\epsilon$ in the formulations of our methods on MNIST.}
        \label{fig:impactepmnist}
\end{figure}

Fig. \ref{fig:impactepmnist} illustrates the convex nature observed in the F1-score as a function of the epsilon parameter in MNIST. Evidence from all datasets is provided in Fig. \ref{fig:impactepsilon} in \ref{sec:app_ablation}. For comparison, we considered a higher magnitude ($\sigma^2_\epsilon=10^2$), which effectively models randomness or BLS, since the effect of the curve is almost entirely lost. We also gradually reduced the noise. Our results indicate that including $\epsilon$ is essential and an optimal value can be found. A small but sufficient amount of noise improves performance ($\sigma^2_\epsilon=1$), while larger magnitudes, which revert to BLS behavior, degrade performance. At the same time, using an almost deterministic basis also degrades performance, probably because relying only on the curve encourages redundancy. For instance, Gelu and Sigmoid methods are particularly sensitive to this issue, leading to learning proportionally similar patterns. In conclusion, our findings suggest that a small degree of randomness enhances the exploration of diverse representations, whereas excessive randomness obstructs effective pattern learning.

\subsection{Interpretability}\label{sec:int}

In this subsection, we examined both theoretical and practical benefits of our method regarding the interpretability provided by the weights.

Despite the simplicity of linear learning, BLS typically lacks integrated interpretability considerations. Considering that BLS performs a linear ridge regression to define the weights of neurons in the last layer, it has interpretability; for instance, we can get the most important neurons per class in classification tasks. However, an important question arises about the interpretability of BLS: in light of the random nature, how coherent are explanations for similar inputs? To study this concern, a soft change metric was defined \cite{interpretability}. This metric, denoted by $\hat{\mu}_f$, quantifies the minimal local Lipschitz constant of a function $f$ at a point $x_i$, where $B_\epsilon(x_i) = \{x : ||x - x_i||_2 < \epsilon\}$ denotes the $\epsilon$-radius neighborhood around $x_i$. The metric identifies the least sensitive directional derivative, characterizing the stability of $f$ against input perturbations. Mathematically:

\begin{equation} \label{metric}
\hat{\mu}_f= \underset{x_j \in B_\epsilon(x_i)}{\operatorname{min}} \frac{\|f(x_i) - f(x_j)\|_2}{\|x_i -x_j\|_2} .
\end{equation}

This metric essentially estimates the function's continuity in a mathematical sense, or in machine learning terms, its robustness to local perturbations of the input. Since both SBLS and BLS are linear in the final layer, comparing them requires examining the rate at which the norm of the sampled weights increases. For simplicity, let's say $x$ is a data vector (an observation), $B_k$ is a feature vector, and $w_k$ is the learned weight.\footnote{In the general case, $B_k$ is a matrix, $w_k$ is a vector, and enhanced nodes are a non-linear transformation applied to linear combinations of feature nodes.} Thus, the forward pass of our proposals is a function of the form:

\begin{equation}
    BLS_{B}(x)= \sum^n_{k=1} xB_k w_k,
\end{equation}

\noindent The operation between $x$ and $B_k$ is the dot product. To study the metric (\ref{metric}), we utilize the triangular and Cauchy-Schwarz inequalities:

\begin{align}
|BLS_{B}(x_i) - BLS_{B}(x_j)| &\leq   \sum^n_{k=1} | (x_i -x_j)B_k w_k| \\
& \leq \|x_i -x_j\|_2  \sum^n_{k=1} \|B_k\|_2 | w_k| .
\end{align}

Therefore, we get the following upper bound:

 \begin{equation}
     \hat{\mu}_{BLS_B} \leq \sum^n_{k=1} \|B_k\|_2 |w_k| .
 \end{equation}

The learned weights $w_k$ are a data concern, so we do not have a control, but we constructed the feature vectors $B_k$.  In the case of the classic BLS ($B_{random}$), the bases are sampled from $D$ i.i.d. standard normal distributions, thus following the theory, the norm is distributed according to the chi distribution \cite{xidistribution}. Furthermore, there exists an approximate formula for the growth of this norm: $\sqrt{D-1}(1-1/(4D))$ \footnote{\url{https://en.wikipedia.org/wiki/Chi_distribution}}. On the other hand, for our methods, we can compute these norms:

\begin{align*}
    \|B_{gaussian}\|_2&= \sqrt{\sum_{i=1}^{D} (\phi_i)^2} \; ; \\
\|B_{sigmoid}\|_2&= \sqrt{\sum_{i=1}^{D} (\sigma_i)^2} \; ;\\
\|B_{Gelu}\|_2^2&= \sqrt{\sum_{i=1}^{D} (Gelu_i)^2}.
\end{align*}

\begin{figure}[ht]
    \centering
\includegraphics[height= 6 cm,width=11 cm]{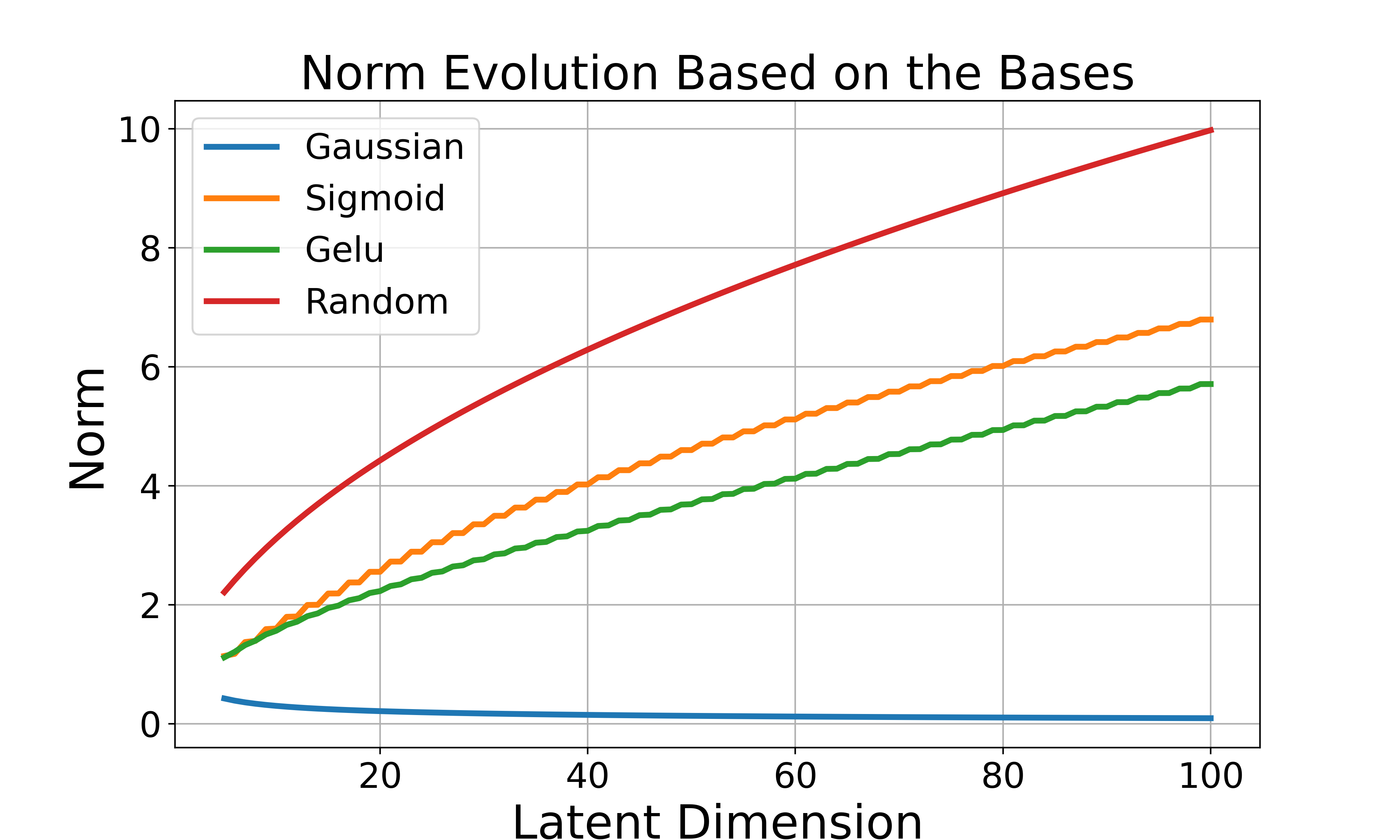}
    \caption{Simulation of the weight model with regard to the norm of the basis. Empirically, we show the lower bound of all proposed methods with respect to BLS. }
    \label{fig:norms_methods}
\end{figure}

Although we do not have easy closed expressions, we can do a simulation to visualize that our norms are effectively and empirically a lower bound of the i.i.d. random sampling of BLS. Fig. \ref{fig:norms_methods} presents this simulation. In conclusion, we expect that, regardless of the problem's dimensionality, our methods could offer greater potential for coherent explanations. 

\begin{figure}[H]
    \centering
    \includegraphics[height= 2in,width=5in]{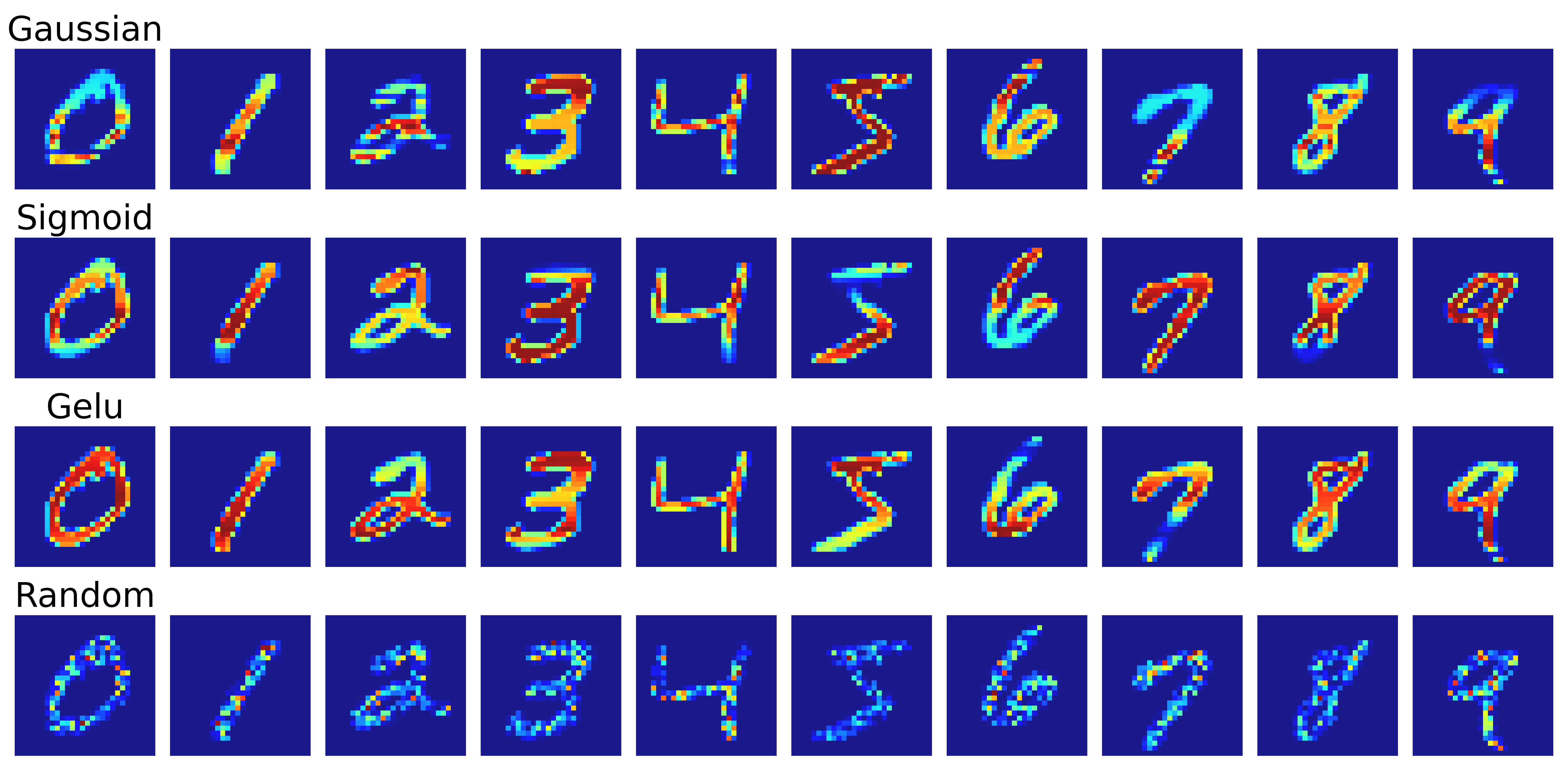}
    \caption{Interpretability case study per classes on MNIST. We applied the most relevant learned feature for one example of each digit. Note: In this scale, blue is not relevant and red is the most relevant pixels.}
    \label{fig:mnistinterpretation}
\end{figure}

To clarify the practical outcome of this analysis, we provide an example. Since the MNIST data features directly reflect the pixel intensity, we can visualize the method straightforwardly. For each method, we select the most important feature per class, as shown in Fig. \ref{fig:mnistinterpretation}. We observe that while the random model learns well, the most important features are often spurious, scattered, or isolated pixels. In contrast, with our method, the most important pixels tend to follow a smooth path, often resembling the digit itself. This indicates that SBLS can learn clearer, more coherent, and meaningful patterns than BLS.

\subsection{Robustness}\label{sec:robus}

\begin{figure}[H]
    \centering
    \includegraphics[height= 2.8in,width=5.3in]{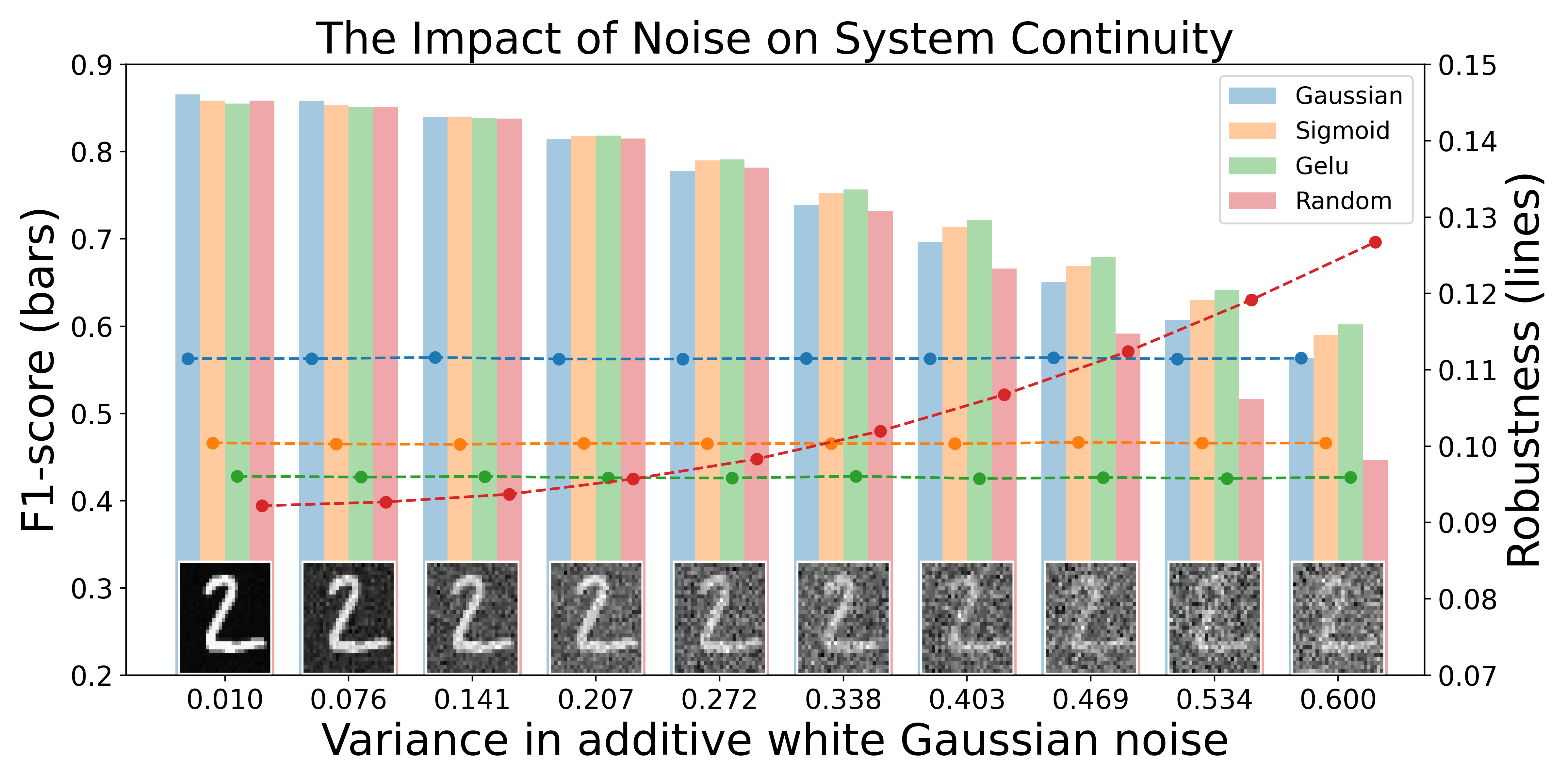}
    \caption{Performance (high is better) and robustness (low is better) behavior against noise fluctuations on MNIST. The images of the digit illustrate the magnitude of the noise. }
    \label{fig:robust}
\end{figure}

In this subsection, we constructed an experiment to assess the robustness of our proposals. We can empirically estimate the metric described in Eq. \ref{metric}. In this experiment, we add different levels of realistic Gaussian white noise to the input during the test phase, from $1\%$ to $30\%$ in ten levels. We evaluated the changes in the system and their performance at each level. Results for all datasets can be found in \ref{sec:app_robust}; Tables \ref{tab:robust} and \ref{tab:robustPerformance} illustrate robustness and performance, respectively. Fig. \ref{fig:robust} shows the results in MNIST. We observe that higher noise levels reduce model performance in all methods. However, the random basis exhibits the lowest performance and declines more sharply. At the same time, Random basis shows an inconsistent robustness trend, transitioning from moderately strong to absolutely the weakest. In contrast, our proposed methods demonstrate stable robustness, maintaining consistent behavior across noise levels, with Gelu and Sigmoid bases achieving the best overall robustness and performance. In the same way that we illustrated the interpretability of digits, our findings align with the capacity of our methods to learn high-level patterns; consequently, they become less sensitive to specific variations in pixel intensity. Our results confirm that SBLS consistently outperforms BLS in noisy conditions in terms of both performance and robustness, highlighting its ability to learn robust representations. Our models are more resilient, but also more accurate, as noise levels increase for both tasks. Except in scenarios with minor input noise, where we observed that BLS gets better robustness only on image classification (MNIST and Coil100), probably due to its own inherent ability to capture random data pixels, although that is not reflected in better performance.

\subsection{Including Prior Knowledge}\label{sec:prior}

\begin{figure}[H]
    \centering
    \includegraphics[height= 4 cm,width=7 cm]{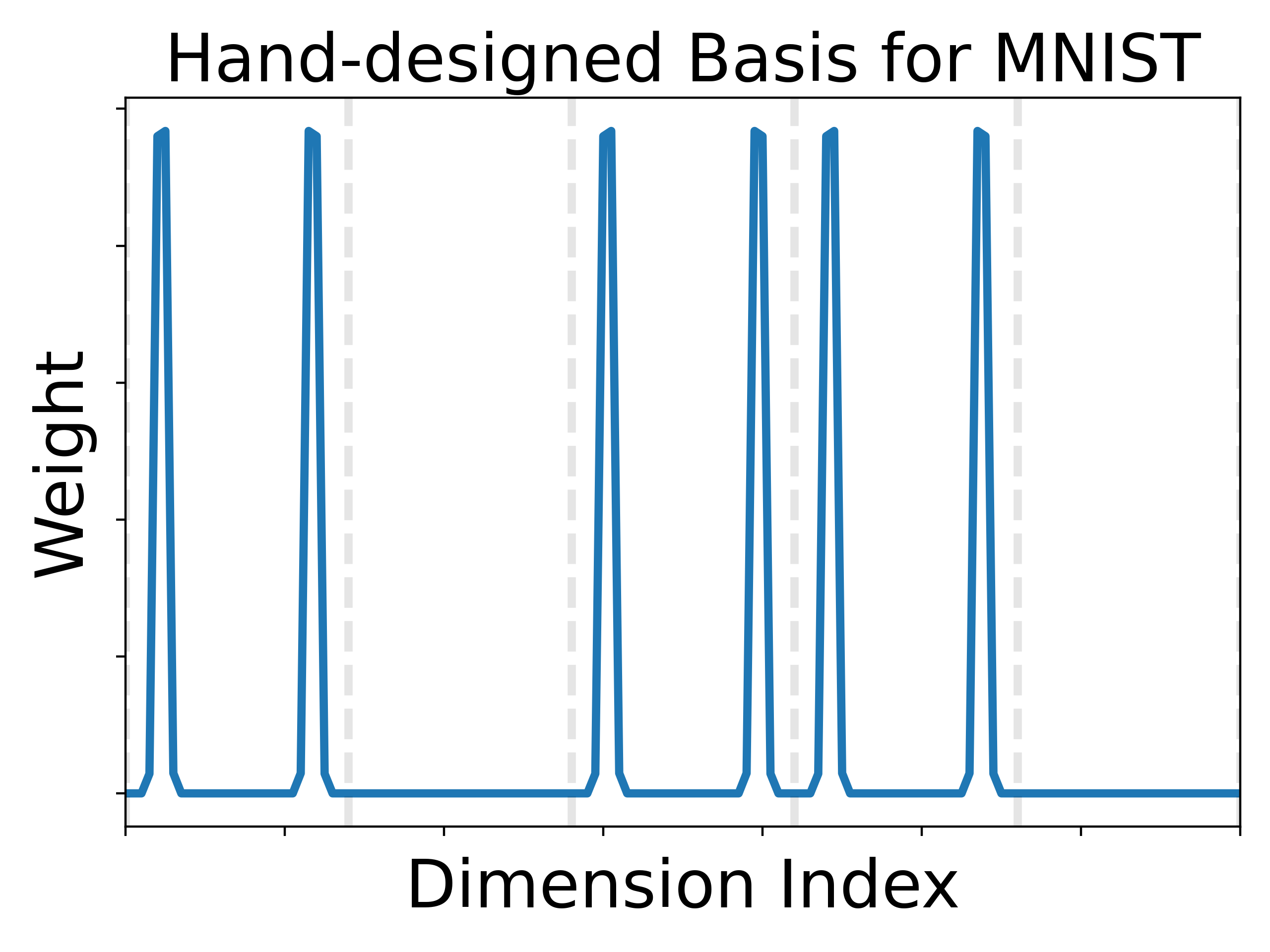}
    \caption{Example of a hand-designed basis. For clarity, we plot only $5/28$ cycles, the other cycles are equal if they have not resulted dropped.}
    \label{fig:prior}
\end{figure}

This subsection demonstrates how our new basis method can integrate conceptual information or prior knowledge straight into the design process. We illustrate this practical advantage using the MNIST dataset. We begin from a flattened version of the original $28 \times 28$ pixel matrix, resulting in $28$ cycles of $28$ data features, each representing a horizontal line of the image. One feature of our design involves resetting the base values to zero every $28$ pixels to address less informative edge pixels. Hence, our design only defines the curve within each cycle, repeating it $28$ times to fill the entire feature space. Another consideration is the need to capture distinctive features on both sides of the image to model circular shapes. For this, we incorporated bimodal Gaussian functions centered on each side of the image. Given the proven effectiveness of Gaussian functions, we structured $50\%$ of the features as Gaussian curves within each cycle, while the remaining $50\%$ consisted of bimodal Gaussian distributions within the cycles. Finally, to encourage neuron specialization, we prioritized sparsity in the basis design by randomly setting half of the $28$ cycles to zero. An example of our basis design is shown in Fig. \ref{fig:prior}.

We validated this hand-designed method using the same architecture and conditions as previous experiments on MNIST, where we reached the best F1-score of $97.39 \pm 0.07$ with our Gaussian proposal. Following our hand-designed basis, we further improved the F1-score to $97.75 \pm 0.09$, demonstrating the potential of SBLS to leverage domain-specific knowledge for improved performance.

\subsection{Incremental Learning}\label{sec:inc}

An aptitude of BLS is the incremental learning capacity. We followed an algorithm described in \cite{blsmethod}, where rapid incremental learning is achieved by adding enhanced nodes. Importantly, the algorithm only needs to compute the pseudoinverse of the additional nodes to update the whole model. Experimentally, we evaluated the capacities of incremental enhanced nodes on MNIST as \cite{blsmethod}, starting from a base system with similar accuracies between methods. This base system has an architecture of $(10;10;100;10^{-8})$. So, we start with $1,000$ enhanced nodes and then do nine steps of $1,000$ enhanced nodes until we reach $10,000$ enhanced nodes. Tab. \ref{tab:basemodel} reports the results of the first one-shot learning or the base system. We include computational times to provide an example of the efficient and accurate properties that SBLS and BLS share.    

\begin{table}[ht]

    \centering
    \begin{tabular}{|c|c|c|}
        \hline
        Method & F1-score & Training time (seconds) \\
        \hline
        Gaussian & $93.54 \pm 0.06$ & $5.91 \pm 0.26$ \\
        Sigmoid & $92.71 \pm 0.05$ & $5.79 \pm 0.05$  \\
        Gelu & $93.05 \pm 0.05$ & $5.94 \pm 0.05$  \\
        Random & $92.7 \pm 0.12$ & $5.81 \pm 0.12$  \\
        \hline
    \end{tabular}   
        \caption{Comparison of the base system for incremental learning on MNIST. 
        Tab. \ref{tab:training_times} details the CPU hardware used for the experiments.
        \label{tab:basemodel}}
\end{table}

\begin{figure}[H]
        \centering
        \includegraphics[height= 6 cm,width=12 cm]{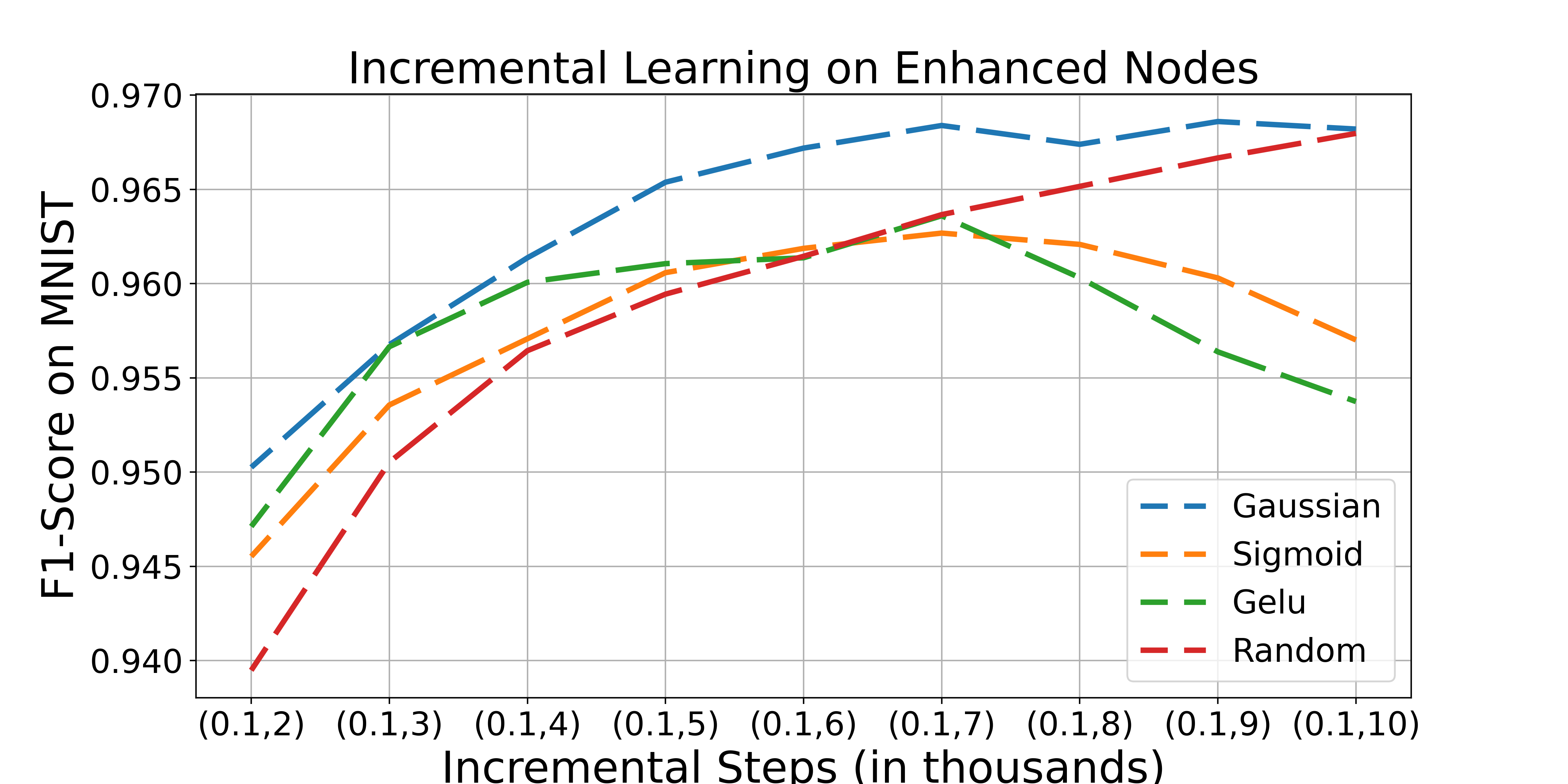}
        \caption{Incremental performance behavior of the proposals and the classic BLS on MNIST.}
        \label{fig:incremental}
\end{figure}

Fig. \ref{fig:incremental} presents the incremental results. We could say that all models are compatible with incremental learning. However, classic random and Gaussian features appear as a more competitive technique. Possibly, the $Sigmoid$ and $Gelu$ basis saturate the performance because they usually induce similar or proportional patterns. In general, it is important to note that, regardless of the base system and their ways to construct nodes, all methods remain compatible for use in the incremental learning phases. Therefore, the incremental learning capabilities of BLS can be applied to our methods. In future work, we plan to evaluate these capacities in systems that require real-time updating and prediction, such as recommender systems.

\section{Conclusion}\label{sec13}

Our work introduces a novel perspective on feature generation in randomized neural networks, challenging the conventional assumption of independent and identically distributed sampling (i.i.d.) By integrating basis functions into the feature generation process, our proposal, the Structured Broad Learning System (SBLS), gains the ability to capture meaningful high-level patterns, leading to improvements in performance, robustness, and interpretability compared to classic BLS, while retaining its efficiency and incremental learning capabilities. The structured nature of our approach reinterprets the BLS framework and enables a more controlled and systematic exploration of the feature space, facilitating efficient linear learning to fit patterns in the data, even in high-dimensional and high-noise scenarios. In addition, the smooth bases provide a more intuitive understanding of the importance of features and their contributions to the final predictions. This interpretability is especially valuable in applications where understanding the model's decision-making process is critical. Furthermore, we demonstrate how to incorporate task-specific knowledge into the basis construction process. Additionally, the capacity of SBLS to capture patterns among data enhances its generalization and robustness to noise, which is particularly beneficial in real-world scenarios where data is usually noisy or incomplete. 

However, SBLS has limitations that require further study. The combination of bases in feature nodes and their connection with data topology deserve attention. Although SBLS excels in tabular benchmarks, its performance with complex structured inputs such as graphs or sequences requiring complex hierarchical features remains open. Overall, this work opens new avenues for research in reservoir computing or efficient neural networks by emphasizing the value of inductive bias in feature generation.

\paragraph{\textbf{Future Work}} Future work will explore alternative basis (or combination criteria), their theoretical properties, and take advantage of the benefits of SBLS in real-world applications. In particular, we aim to explore the potential of hand-designed or structured bases to enhance performance in time series forecasting, especially in cases where recurrent neural networks, such as echo state networks, rely heavily on i.i.d. weight sampling. Besides, applying our advancements to other randomized neural networks, like low-dimensional sparse autoencoders for data completeness, offers a promising research direction beyond classification and regression, with potential applications in semi-supervised learning \cite{10735188}, domain adaptation \cite{yang2025single}, recommender systems \cite{10650977}, spatiotemporal inference \cite{10736955}, cost-sensitive hierarchical classification \cite{10981626}, and information retrieval \cite{mallea2025intramodal}.

\section*{Acknowledgements}
Supported by the 'Siemens Energy AI Chair: Energy Sustainability for a Decarbonized Society 5.0' (TSI-100930-2023-5), funded by the Secretary of State for Digitalization and Artificial Intelligence through the ENIA 2022 Chairs call, and co-funded by the European Union-Next Generation EU.

\bibliographystyle{elsarticle-num}
\bibliography{sn-bibliography}


\appendix
\section{Proof of the theorem 1} \label{sec:proof}

\begin{proof}
Let's consider $\hat{f}_{m,n}(x)=\left[ Z^n \;| \; H^m \right] W = f_Z(x)+f_H(x)$, where
$$f_Z(x)=\sum_{i=1}^{n}\sum_{j=1}^{L} w_{Z_{i}^j} Z^j_i = \sum_{i=1}^{nL}w_{Z_i}g(x w_i + b_i)$$
and 
$$f_H(x)=\sum_{i=1}^{m}\sum_{j=1}^{L} w_{H_{i}^j} H^j_i = \sum_{i=1}^{mL}w_{H_i}g(x w_i + b_i),$$

where $g$ is a bounded and absolutely integrable function, although extensions exist to any bounded non-constant piecewise continuous functions \cite{huang2024universal}. Note that in SBLS, only the last layer weights $W$, or $\{w_{Z_i}\}_i$ and $\{w_{H_i}\}_i$ are learned.

The demonstration consists of three steps: 1) Approximate $f-f_Z$ by a function $f_c$. 2) Approximate $f_c$ by $f_H$. 3) Approximate $f$ by $\hat{f}$.

\paragraph{First step}

Note that the residual of the feature nodes $f_r=f-f_z$ is bounded and integrable. Therefore, there exists a function $f_c \in C([0,1]^2)$ such that for any $\epsilon>0$, we have $\rho_{K}(f_r,f_c; \mu) \leq \epsilon/2$ \cite{universal}.

Analogously, approximating any linear function $f_L(x) = x w*$ requires that the feature nodes can be made arbitrarily close to $w*$. This is possible if and only if the set of basis vectors spans the space $[0,1]^d$.  This is easily guaranteed by the fact that the set of singular matrices has measure zero in the space of all matrices. Thus, sampling from the continuous distribution induced by SBLS yields a non-singular matrix with probability one, or equivalently, the resulting vectors almost surely form a sectorial basis of the space.

\paragraph{Second step}

 The function $f_c$ has a limit-integral representation:

\begin{equation}\label{eq:integral_form}
    f_c(x) = \lim_{\alpha \to \infty} \lim_{\Omega \to \infty} \int_{W^d} F_{\alpha, \Omega}(\omega) \, g(\alpha \omega \cdot x + b) \, d\omega,
\end{equation}

where the parameters $\omega$ and $(\Omega, \alpha)$, the support $W^d$, bias $b$, and the function $F$ are mathematical objects described in detail in \cite{stochastichoice}. Then, they applied a simple Monte Carlo estimation because the parameters $\omega$ were sampled from a uniform distribution. However, in SBLS, the enhanced node weights are generated from a specific, non-uniform distribution $p$. Consequently, we apply to \eqref{eq:integral_form} a standard reparameterization in the Monte Carlo estimation:

$$\int_{W^d} F_{\alpha, \Omega}(\omega) \, g(\alpha \omega \cdot x + b) \, \dfrac{p(\omega)d\omega}{p(\omega)}= \EX_\mu \left[\dfrac{F_{\alpha, \Omega}(\xi) \, g(\alpha \xi \cdot x + b)}{p(\xi)}\right],$$
where $\mu(d\omega)= p(\omega)d\omega$. By the Law of Large Numbers, this expectation can be approximated by the sample mean. If we draw $m$ independent samples $\omega_i$ from the SBLS distribution $p$, then we can write 

\begin{equation}\label{eq:mc}
    \int_{W^d} F_{\alpha, \Omega}(\omega) \, g(\alpha \omega \cdot x + b) \, d\omega
\approx \frac{4 \Omega^d}{m} \sum_{i=1}^{m} \dfrac{F_{\alpha, \Omega}(\omega_i)}{p(\omega_i)} \, g(\alpha \omega_i \cdot x + b_i).
\end{equation}

Defining
\[
w_{H_i} = \left(\frac{4 \Omega^d}{m}\right) \dfrac{F_{\alpha, \Omega}(\omega_i)}{p(\omega_i)}, \quad i = 1, \cdots, m
\]
and considering the random variable $\alpha \omega$ as $w$, we can introduce $f_H$:

$$ \frac{4 \Omega^d}{m} \sum_{i=1}^{m} \dfrac{F_{\alpha, \Omega}(\omega_i)}{p(\omega_i)} \, g(\alpha \omega_i \cdot x + b_i)= f_H(x)$$

Subsequently, we examine:

$$I_m=  \int_{W^d} F_{\alpha, \Omega}(\omega) \, g(\alpha \omega \cdot x + b) \, d\omega
- f_H(x). $$

Using Fubini's theorem, we can take the limit $m \to \infty$ for the Monte Carlo estimation (choosing a bound of $\epsilon^2/4$):

$$\rho_{K}(f_c,f_H; \mu)^2= E_\mu[\int_K I_m^2]= \int_K E_\mu[I_m^2] \leq \epsilon^2/4.$$ 

Finally, we obtained $\rho_{K}(f_c,f_H; \mu) \leq \epsilon/2$.

\paragraph{Third step}

To conclude, we used the triangular inequality:

\begin{align*}
    \rho_{K}(f,\hat{f}_{n,m}; \mu) &= \rho_{K}(f_r,f_H; \mu)\\
    &\leq \rho_{K}(f_r,f_c; \mu)+ \rho_{K}(f_c,f_H; \mu)\\
    &\leq \epsilon/2 +\epsilon/2 = \epsilon.
\end{align*}

Since both components of the function can be approximated arbitrarily well, their sum can also be approximated arbitrarily well by the SBLS network. These convergence bounds require taking the limit in terms of $n$ and $m$, thus equivalently, we obtained \eqref{eq:limit_final}.

\vspace{0.25 cm}

\end{proof}

\section{Methods} \label{sec:methods}

We compared our SBLS in their three variants (Gaussian, Sigmoid, and Gelu) with popular methods that can be used for classification or regression problems.  In detail, we compared SBLS with the following methods.

\begin{itemize}
    \item Broad Learning System (BLS) \cite{blsmethod}. BLS is a randomized neural network that emulates a wide neural network structure. All neuron weights, aside from those in the last layer, are randomly drawn from an i.i.d. Gaussian distribution. We followed our own implementation of the classic BLS with the hyperparameters reported in Sec. \ref{sec:im_details}. For example, we didn't considered extra finetuning steps as sparse autoencoders.
    
    \item $D\&BLS$ \cite{residual}. This method uses a stacked BLS enhanced by residual boosting, where multiple lightweight BLS subsystems are sequentially layered. Each layer refines feature representations by augmenting inputs with prior layer outputs, while leveraging residual learning to capture remaining errors. The optimization process involves solving the pseudoinverse multiple times. The results presented in this article using $D\&BLS$ correspond to those reported in \cite{residual}.
    
    \item Support Vector Machine (SVM) \cite{SVM}. SVM can efficiently perform non-linear classification using the kernel trick, representing the data only through a set of pairwise similarity comparisons between the original data points using a kernel function, which transforms them into coordinates in a higher-dimensional feature space Tuned in terms of the regularization parameter and the kernel parameter. The results presented in this article using SVM correspond to those reported in \cite{residual}.
    
    \item Least Squares SVM (LSSVM) \cite{LSSVM}. In this version one finds the solution by solving a set of linear equations instead of a convex quadratic programming (QP) problem for classical SVMs. We reported the results in \cite{residual}. Tuned in terms of the regularization parameter and the kernel parameter. The results presented in this article using LSSVM correspond to those reported in \cite{residual}.
    
    \item Random Forest \cite{RF} (RF). is an ensemble learning method that constructs multiple decision trees using bootstrap samples of the dataset and aggregates their predictions to improve accuracy and mitigate overfitting. Each tree in the forest grows to its maximum depth, expanding nodes until all leaves are pure, determined by the Gini impurity criterion for classification or the squared error criterion for regression.  The scikit-learn \cite{scikit-learn} implementation was employed for classification and regression. In classification, nodes expand until leaves are pure or house fewer than two samples, selecting features by the square root of the total data features. In regression, nodes grow until leaves are pure, considering all data features for splits.
    
    \item Ridge regression \cite{ridge}. Following the scikit-learn \cite{scikit-learn} implementation, this method is a linear regression model that incorporates a Tikhonov regularization term to prevent overfitting (set to 1). For classification tasks, the model first transforms the target labels into numbers and treats classification as a regression problem. In multiclass scenarios, ridge regression is extended to a multi-output regression framework.

    \item The multilayer perceptron \cite{mlp} (MLP). MLP is a feedforward neural network trained using backpropagation. We utilized a single hidden layer consisting of 100 neurons with Relu activation. The model is optimized using the Adam variant of Stochastic Gradient Descent (SGD) and minimizes the log-loss function for classification tasks and the squared error for regression. Following the scikit-learn \cite{scikit-learn} implementation, the model undergoes training for up to 200 epochs if convergence is not achieved, with a tolerance of 0.0001, and a fixed learning rate of 0.001.
    
    \item TabM \cite{tabM}. TabM incorporates an ensembling strategy within a single MLP framework using Batch ensemble adapters, simulating multiple implicit models sharing parameters. This design achieves superior predictive performance, surpassing attention-based and retrieval-augmented models on key public tabular benchmarks. We adhered to the standard setup of three linear layers with 512 neurons, ReLU activation, and a dropout rate of 0.1. For example, this results in a total of 1,246,016 parameters on the MNIST dataset. The model is trained with MSE or Cross-entropy loss for regression and classification tasks, respectively. Training was conducted over 100 epochs, optimized with Adam, a learning rate of $2\cdot 10^{-3}$, and weight decay of $3\cdot 10^{-4}$.
    \end{itemize}

\section{Ablation Results}\label{sec:app_ablation}

\begin{figure}[H]
    \centering
    \includegraphics[height= 5 cm,,width=9 cm]{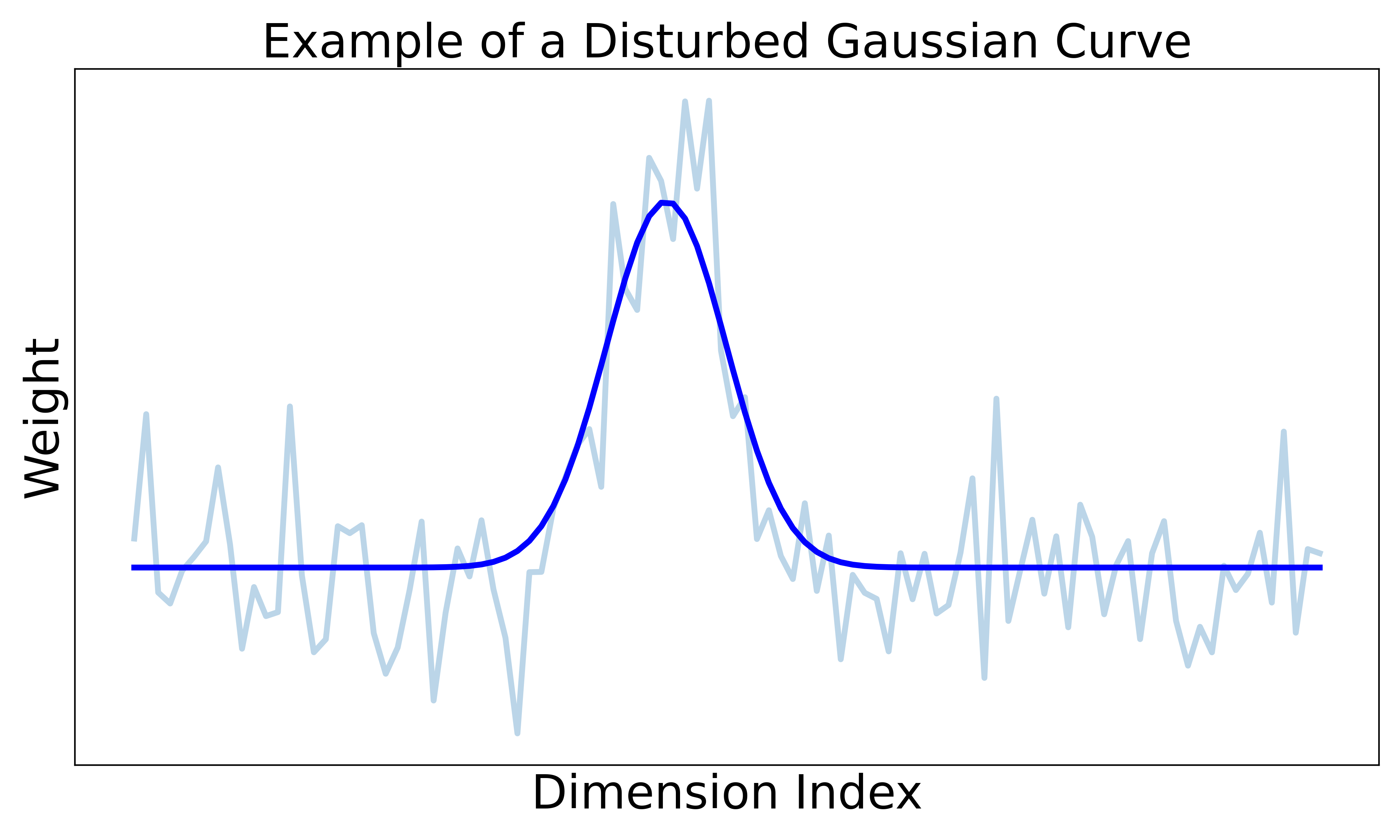}
    \caption{Representation of an empirical optimal curve. Example of a disturbed Gaussian curve with  $\epsilon \sim \mathcal{N}\left(0, 1 \right) $ and scaling $\epsilon$ to be in the range of the curve. }
    \label{fig:disturbed}
\end{figure}
\begin{figure}[H]
    \centering

    \begin{minipage}{0.6\linewidth}
        \centering
        \includegraphics[height= 4 cm,width=7.5 cm]{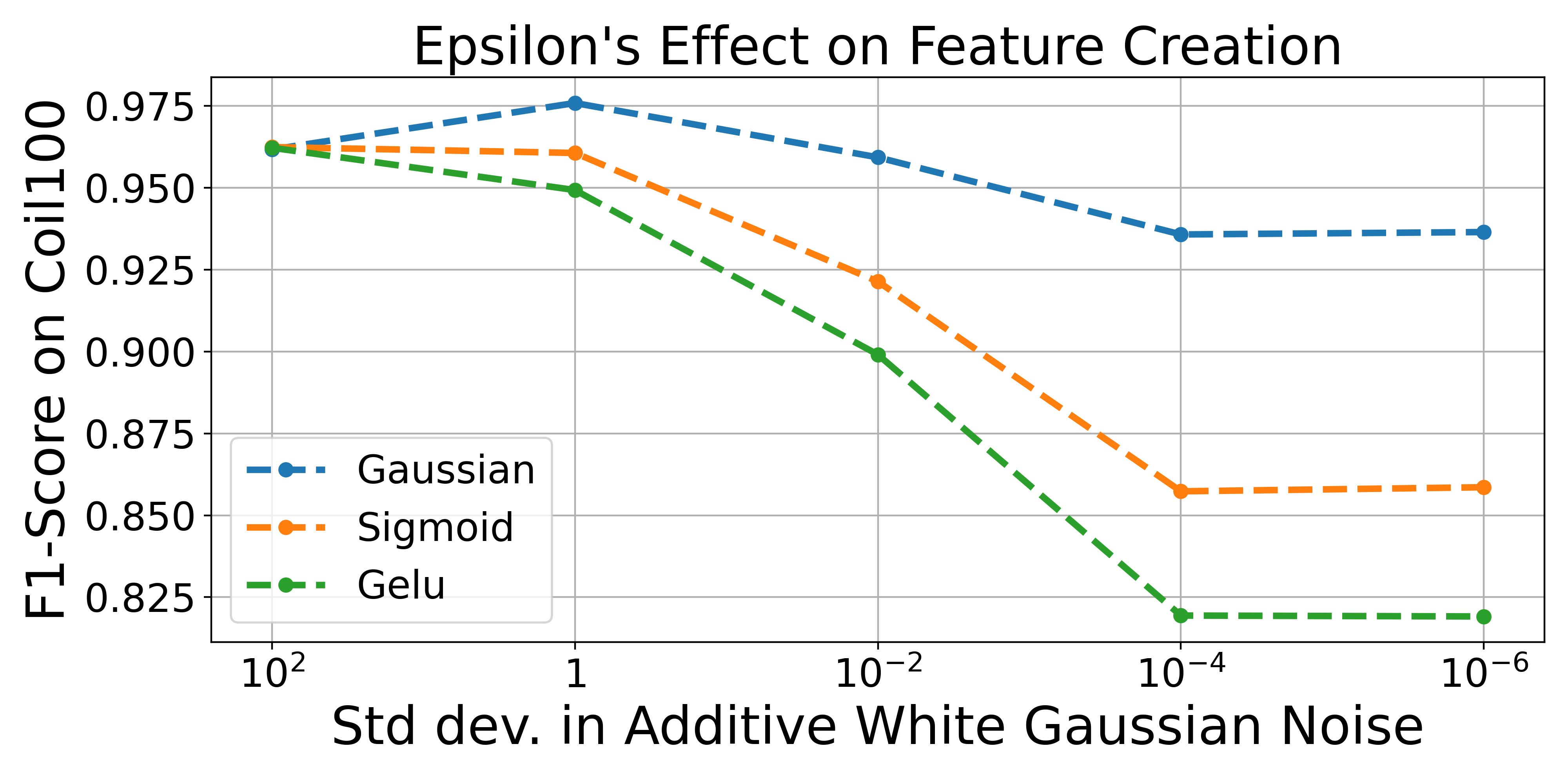}
        \\ a) Coil100.
    \end{minipage}

    \vspace{0.5cm} 

    \begin{minipage}{0.48\linewidth}
        \centering
        \includegraphics[height= 4 cm,width=7.5 cm]{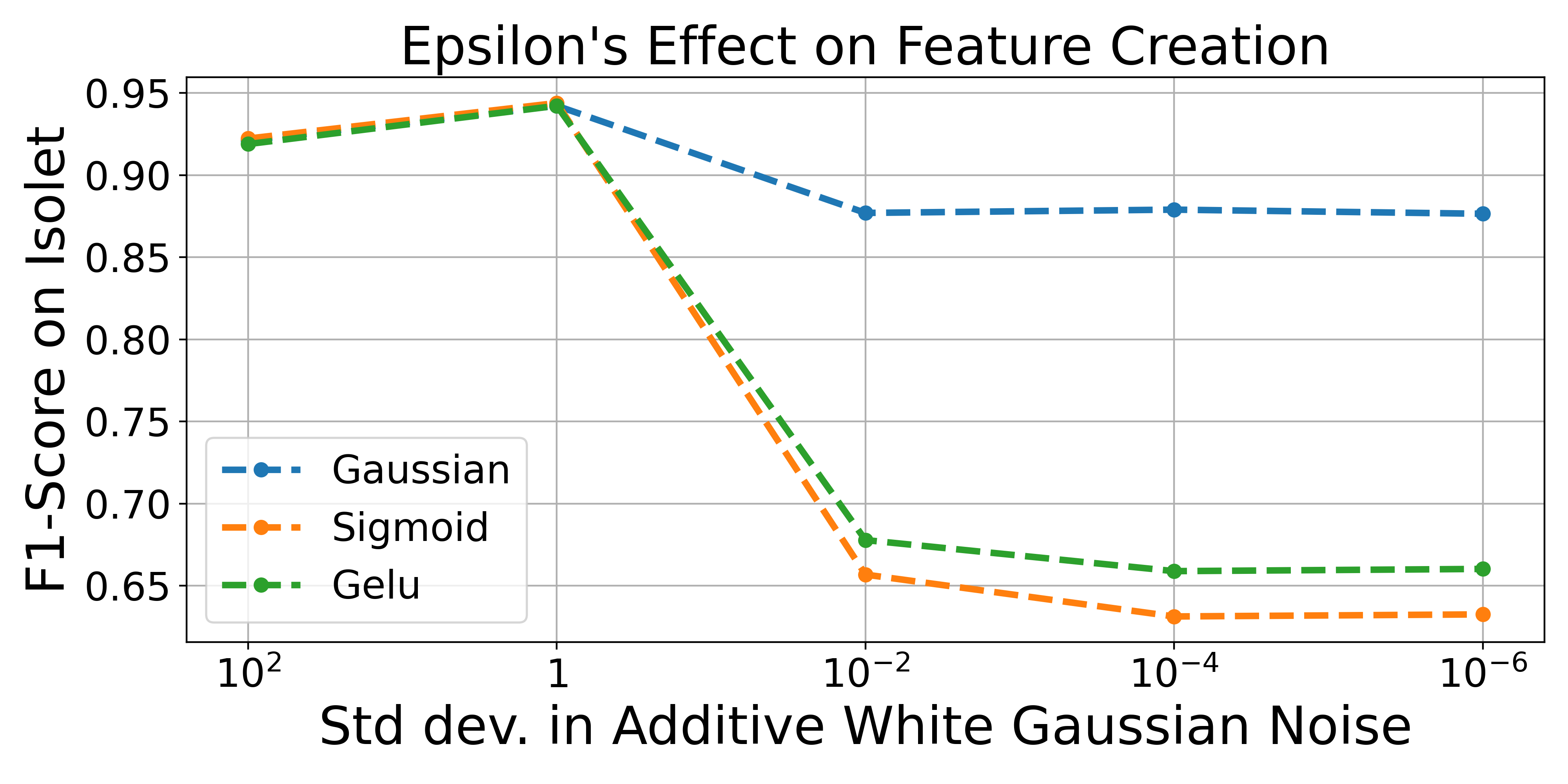}
        \\ b) Isolet.
    \end{minipage}
    \hfill
    \begin{minipage}{0.48\linewidth}
        \centering
        \includegraphics[height= 4 cm,width=7.5 cm]{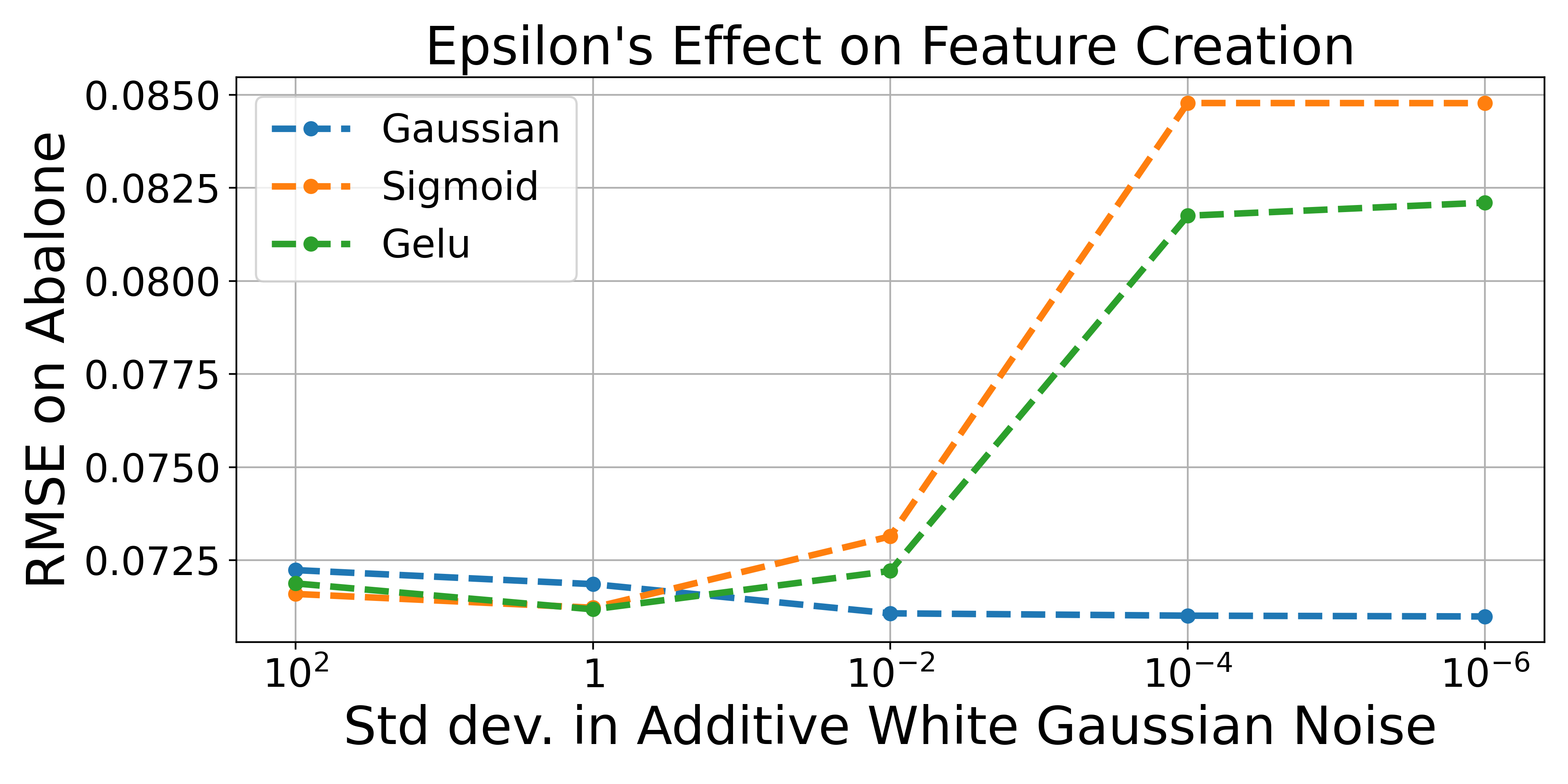}
        \\ c) Abalone.
    \end{minipage}

    \vspace{0.5cm} 

    \begin{minipage}{0.45\linewidth}
        \centering
        \includegraphics[height= 4 cm,width=7.5 cm]{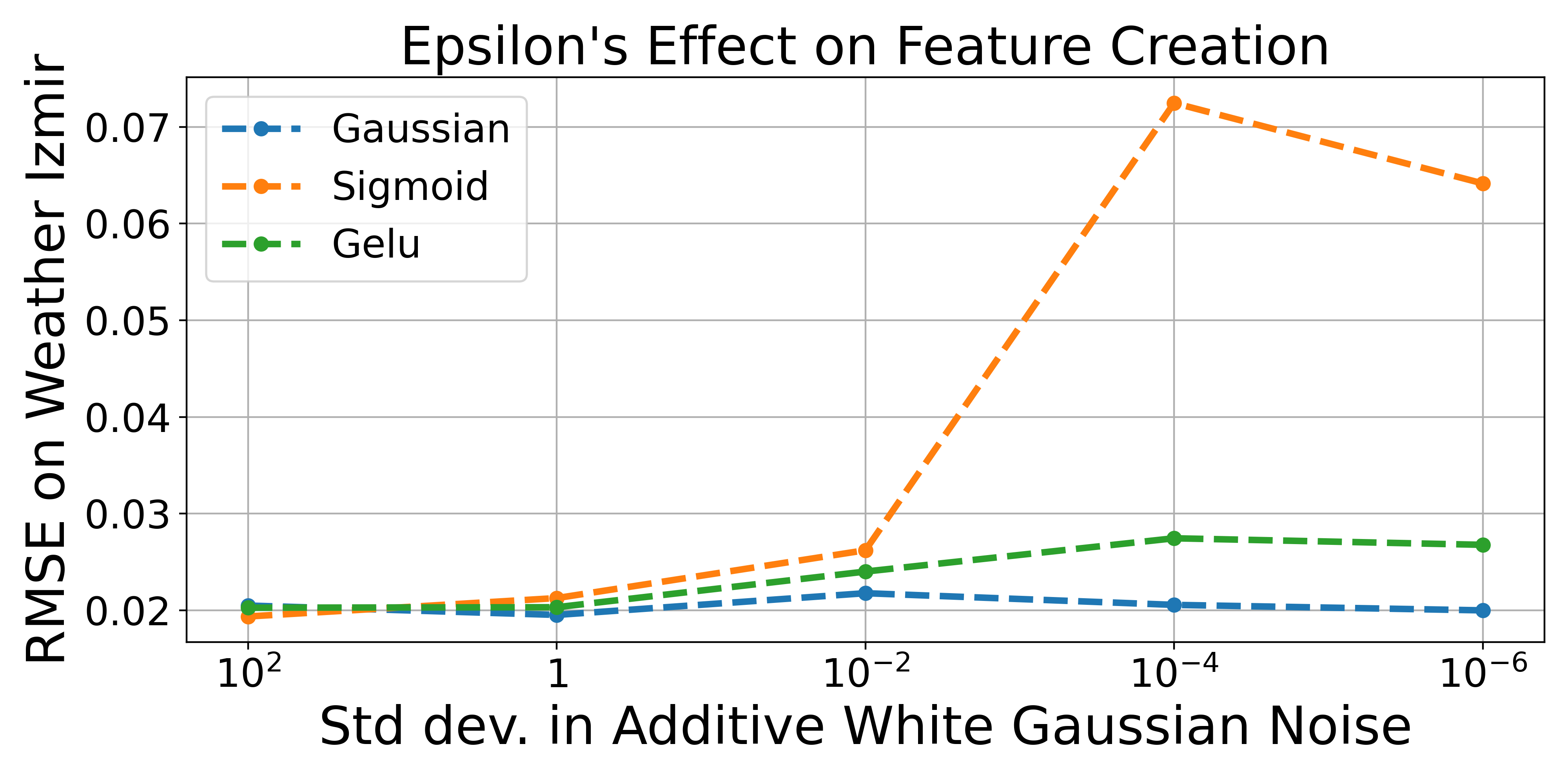}
        \\ d) Weather Izmir.
    \end{minipage}
    \hfill
    \begin{minipage}{0.45\linewidth}
        \centering
        \includegraphics[height= 4 cm,width=7.5 cm]{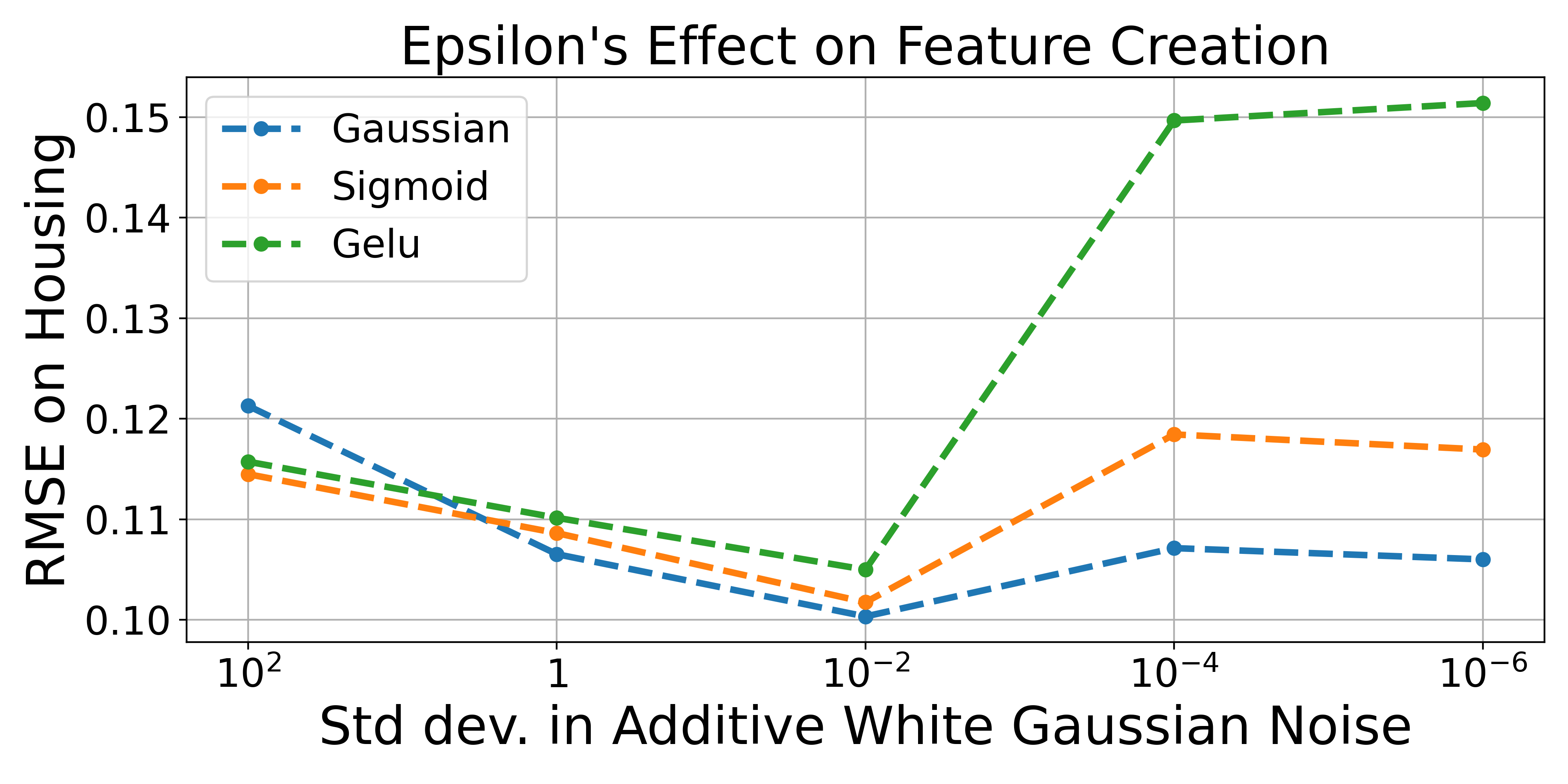}
        \\ e) Housing.
    \end{minipage}

    \caption{Ablation study on the performance results varying additive noise $\epsilon$ in the formulations of our methods.}
    \label{fig:impactepsilon}
\end{figure}

\section{Robustness Results}\label{sec:app_robust}
\begin{sidewaystable}[h!]
\centering
\resizebox{\textwidth}{2.5 cm}{%
\begin{tabular}{|c|c|c|c|c|c|c|c|c|c|c|c|}
\hline
Dataset & Method & Level 1 (0.01) & Level 2 (0.0422) & Level 3 (0.0744) & Level 4 (0.1067) & Level 5 (0.1389) & Level 6 (0.1711) & Level 7 (0.2033) & Level 8 (0.2356) & Level 9 (0.2678) & Level 10 (0.3) \\\hline

\multirow{4}{*}{MNIST} 
 & Gaussian & 0.1115 $\pm$ 0.0004 & 0.1115 $\pm$ 0.0003 & 0.1116 $\pm$ 0.0003 & 0.1114 $\pm$ 0.0002 & 0.1114 $\pm$ 0.0004 & 0.1115 $\pm$ 0.0002 & 0.1115 $\pm$ 0.0003 & \textbf{0.1116 $\pm$ 0.0002} & \textbf{0.1114 $\pm$ 0.0002} & \textbf{0.1115 $\pm$ 0.0003} \\ 
 & Sigmoid  & 0.1004 $\pm$ 0.0002 & 0.1003 $\pm$ 0.0002 & 0.1003 $\pm$ 0.0002 & 0.1004 $\pm$ 0.0002 & 0.1003 $\pm$ 0.0002 & \textbf{0.1003 $\pm$ 0.0003} & \textbf{0.1003 $\pm$ 0.0002} &\textbf{ 0.1005 $\pm$ 0.0003} & \textbf{0.1004 $\pm$ 0.0002} & \textbf{0.1004 $\pm$ 0.0003} \\ 
 & Gelu     & 0.0961 $\pm$ 0.0003 & 0.0960 $\pm$ 0.0001 & 0.0960 $\pm$ 0.0003 & 0.0959 $\pm$ 0.0003 & \textbf{0.0958 $\pm$ 0.0003} & \textbf{0.0961 $\pm$ 0.0002} & \textbf{0.0958 $\pm$ 0.0004} & \textbf{0.0959 $\pm$ 0.0002} & \textbf{0.0958 $\pm$ 0.0002} & \textbf{0.0959 $\pm$ 0.0004} \\ 
 & Random   & \textbf{0.0922 $\pm$ 0.0004} & \textbf{0.0927 $\pm$ 0.0002} & \textbf{0.0937 $\pm$ 0.0002} & \textbf{0.0957 $\pm$ 0.0003} & 0.0983 $\pm$ 0.0003 & 0.1020 $\pm$ 0.0003 & 0.1068 $\pm$ 0.0004 & 0.1124 $\pm$ 0.0003 & 0.1192 $\pm$ 0.0005 & 0.1267 $\pm$ 0.0007 \\ \hline
 
\multirow{4}{*}{Coil100} 
& Gaussian & 0.8376 $\pm$ 0.0022 & 0.8378 $\pm$ 0.0022 & 0.8390 $\pm$ 0.0023 & 0.8379 $\pm$ 0.0017 & \textbf{0.8377 $\pm$ 0.0026} & \textbf{0.8378 $\pm$ 0.0020} & \textbf{0.8386 $\pm$ 0.0029} & \textbf{0.8393 $\pm$ 0.0027} & \textbf{0.8407 $\pm$ 0.0017} & \textbf{0.8399 $\pm$ 0.0022} \\ 
& Sigmoid  & 0.8769 $\pm$ 0.0019 & 0.8770 $\pm$ 0.0019 & 0.8779 $\pm$ 0.0021 & 0.8761 $\pm$ 0.0018 & 0.8765 $\pm$ 0.0023 & \textbf{0.8763 $\pm$ 0.0021} & \textbf{0.8769 $\pm$ 0.0024} & \textbf{0.8765 $\pm$ 0.0019} & \textbf{0.8789 $\pm$ 0.0021} & \textbf{0.8779 $\pm$ 0.0018} \\ 
& Gelu     & 0.9652 $\pm$ 0.0027 & 0.9658 $\pm$ 0.0022 & 0.9655 $\pm$ 0.0027 & 0.9631 $\pm$ 0.0028 & 0.9652 $\pm$ 0.0030 & \textbf{0.9650 $\pm$ 0.0020} & \textbf{0.9651 $\pm$ 0.0025} & \textbf{0.9657 $\pm$ 0.0033} & \textbf{0.9669 $\pm$ 0.0016} & \textbf{0.9661 $\pm$ 0.0018} \\ 
& Random   & \textbf{0.5920 $\pm$ 0.0012} & \textbf{0.6139 $\pm$ 0.0014} & \textbf{0.6660 $\pm$ 0.0020} & \textbf{0.7429 $\pm$ 0.0033} & 0.8450 $\pm$ 0.0029 & 0.9763 $\pm$ 0.0053 & 1.1226 $\pm$ 0.0046 & 1.2929 $\pm$ 0.0095 & 1.4699 $\pm$ 0.0075 & 1.6680 $\pm$ 0.0049 \\ \hline

\multirow{4}{*}{Isolet} 
 & Gaussian & \textbf{0.0981 $\pm$ 0.0009} & \textbf{0.0975 $\pm$ 0.0004} & \textbf{0.0979 $\pm$ 0.0007} & \textbf{0.0975 $\pm$ 0.0008} & \textbf{0.0979 $\pm$ 0.0007} & \textbf{0.0978 $\pm$ 0.0008} & \textbf{0.0971 $\pm$ 0.0005} & \textbf{0.0977 $\pm$ 0.0009} & \textbf{0.0974 $\pm$ 0.0005} & \textbf{0.0971 $\pm$ 0.0006} \\ 
 & Sigmoid  & \textbf{0.0931 $\pm$ 0.0005} & \textbf{0.0932 $\pm$ 0.0009} & \textbf{0.0928 $\pm$ 0.0005} & \textbf{0.0927 $\pm$ 0.0007} & \textbf{0.0930 $\pm$ 0.0007} & \textbf{0.0930 $\pm$ 0.0006} & \textbf{0.0930 $\pm$ 0.0004} & \textbf{0.0926 $\pm$ 0.0008} & \textbf{0.0930 $\pm$ 0.0005} & \textbf{0.0929 $\pm$ 0.0008} \\ 
 & Gelu     & \textbf{0.0960 $\pm$ 0.0005} & \textbf{0.0960 $\pm$ 0.0008} & \textbf{0.0963 $\pm$ 0.0006} & \textbf{0.0961 $\pm$ 0.0009} & \textbf{0.0958 $\pm$ 0.0009} & \textbf{0.0962 $\pm$ 0.0006} & \textbf{0.0955 $\pm$ 0.0005} & \textbf{0.0964 $\pm$ 0.0008} & \textbf{0.0958 $\pm$ 0.0006} & \textbf{0.0956 $\pm$ 0.0008} \\ 
 & Random   & 0.1188 $\pm$ 0.0009 & 0.1187 $\pm$ 0.0007 & 0.1187 $\pm$ 0.0009 & 0.1191 $\pm$ 0.0010 & 0.1189 $\pm$ 0.0008 & 0.1187 $\pm$ 0.0011 & 0.1190 $\pm$ 0.0007 & 0.1190 $\pm$ 0.0007 & 0.1187 $\pm$ 0.0012 & 0.1195 $\pm$ 0.0009 \\ \hline

\multirow{4}{*}{Abalone} 
 & Gaussian & \textbf{1.2160 $\pm$ 0.0174} & \textbf{1.1934 $\pm$ 0.0163} & \textbf{1.2078 $\pm$ 0.0258} & \textbf{1.2141 $\pm$ 0.0164} & \textbf{1.2186 $\pm$ 0.0235} & \textbf{1.2369 $\pm$ 0.0178} & \textbf{1.2483 $\pm$ 0.0187} & \textbf{1.3050 $\pm$ 0.0330} & \textbf{1.3313 $\pm$ 0.0304} & \textbf{1.3482 $\pm$ 0.0220} \\ 
 & Sigmoid  & 2.5579 $\pm$ 0.0507 & 2.5155 $\pm$ 0.0254 & 2.5205 $\pm$ 0.0494 & 2.5353 $\pm$ 0.0373 & 2.5188 $\pm$ 0.0443 & 2.5323 $\pm$ 0.0432 & 2.5271 $\pm$ 0.0522 & 2.5636 $\pm$ 0.0465 & 2.5829 $\pm$ 0.0435 & 2.6068 $\pm$ 0.0366 \\ 
 & Gelu     & 2.8399 $\pm$ 0.0651 & 2.8087 $\pm$ 0.0337 & 2.8011 $\pm$ 0.0507 & 2.8247 $\pm$ 0.0360 & 2.7959 $\pm$ 0.0359 & 2.8242 $\pm$ 0.0416 & 2.7984 $\pm$ 0.0526 & 2.8393 $\pm$ 0.0485 & 2.8475 $\pm$ 0.0438 & 2.8657 $\pm$ 0.0602 \\ 
 & Random   & 1.8305 $\pm$ 0.0340 & 1.7902 $\pm$ 0.0218 & 1.7790 $\pm$ 0.0367 & 1.7663 $\pm$ 0.0281 & 1.7309 $\pm$ 0.0240 & 1.7050 $\pm$ 0.0300 & 1.6725 $\pm$ 0.0359 & 1.6446 $\pm$ 0.0307 & 1.6222 $\pm$ 0.0199 & 1.5954 $\pm$ 0.0237 \\ \hline

\multirow{4}{*}{Weather Izmir} 
 & Gaussian & \textbf{0.0583 $\pm$ 0.0008} & \textbf{0.0571 $\pm$ 0.0014} & \textbf{0.0573 $\pm$ 0.0023} & \textbf{0.0579 $\pm$ 0.0015} & \textbf{0.0574 $\pm$ 0.0013} & \textbf{0.0575 $\pm$ 0.0013} & \textbf{0.0574 $\pm$ 0.0015} & \textbf{0.0571 $\pm$ 0.0013} & \textbf{0.0579 $\pm$ 0.0014} & 0.0585 $\pm$ 0.0017 \\ 
 & Sigmoid  & \textbf{0.0579 $\pm$ 0.0008} & \textbf{0.0570 $\pm$ 0.0012} & \textbf{0.0566 $\pm$ 0.0023} & \textbf{0.0575 $\pm$ 0.0014} & \textbf{0.0571 $\pm$ 0.0014} & \textbf{0.0571 $\pm$ 0.0016} & \textbf{0.0572 $\pm$ 0.0016} & \textbf{0.0567 $\pm$ 0.0015} & \textbf{0.0575 $\pm$ 0.0014} & \textbf{0.0578 $\pm$ 0.0017} \\ 
 & Gelu     & \textbf{0.0579 $\pm$ 0.0008} & \textbf{0.0570 $\pm$ 0.0013} & \textbf{0.0568 $\pm$ 0.0022} & \textbf{0.0577 $\pm$ 0.0014} & \textbf{0.0572 $\pm$ 0.0013} & \textbf{0.0572 $\pm$ 0.0015} & \textbf{0.0572 $\pm$ 0.0014} & \textbf{0.0568 $\pm$ 0.0014} & \textbf{0.0576 $\pm$ 0.0014} & \textbf{0.0579 $\pm$ 0.0017} \\ 
 & Random   & 0.0593 $\pm$ 0.0008 & 0.0581 $\pm$ 0.0012 & 0.0579 $\pm$ 0.0024 & 0.0589 $\pm$ 0.0014 & 0.0583 $\pm$ 0.0011 & 0.0583 $\pm$ 0.0015 & 0.0582 $\pm$ 0.0015 & 0.0579 $\pm$ 0.0013 & 0.0588 $\pm$ 0.0014 & 0.0590 $\pm$ 0.0017 \\ \hline

\multirow{4}{*}{Housing} & Gaussian & \textbf{0.3407$\pm$0.0221} & \textbf{0.3341$\pm$0.0133} & \textbf{0.3429$\pm$0.0178} & \textbf{0.3791$\pm$0.0233} & \textbf{0.3770$\pm$0.0273} & \textbf{0.4127$\pm$0.0285} & \textbf{0.4093$\pm$0.0362} & \textbf{0.4346$\pm$0.0264} & \textbf{0.4734$\pm$0.0432} & \textbf{0.5161$\pm$0.0606} \\
        & Sigmoid & \textbf{0.2995$\pm$0.0231} & \textbf{0.2953$\pm$0.0264} & \textbf{0.2979$\pm$0.0198} & \textbf{0.3248$\pm$0.0222} & \textbf{0.3151$\pm$0.0257} & \textbf{0.3348$\pm$0.0255} & \textbf{0.3696$\pm$0.0199} & \textbf{0.3656$\pm$0.0169} & \textbf{0.4217$\pm$0.0330} & \textbf{0.4136$\pm$0.0345} \\
        & Gelu & \textbf{0.2736$\pm$0.0179} & \textbf{0.2680$\pm$0.0205} & \textbf{0.2637$\pm$0.0145} & \textbf{0.2815$\pm$0.0205} & \textbf{0.2699$\pm$0.0133} & \textbf{0.2805$\pm$0.0117} & \textbf{0.2927$\pm$0.0141} & \textbf{0.2815$\pm$0.0147} & \textbf{0.3027$\pm$0.0232} & \textbf{0.2933$\pm$0.0108} \\
        & Random & 0.3546$\pm$0.0192 & 0.3488$\pm$0.0252 & 0.3665$\pm$0.0190 & 0.4079$\pm$0.0300 & 0.3991$\pm$0.0340 & 0.4711$\pm$0.0340 & 0.4984$\pm$0.0300 & 0.5452$\pm$0.0412 & 0.6397$\pm$0.0519 & 0.6778$\pm$0.0499 \\
        \hline

\end{tabular}
}
\caption{Robustness metric at varying noise levels. A method improving BLS (random) is highlighted in bold. \label{tab:robust}}
\end{sidewaystable}

\begin{sidewaystable}[h!]

\centering
\resizebox{\textwidth}{2.5 cm}{%
\begin{tabular}{|c|c|c|c|c|c|c|c|c|c|c|c|}
\hline
Dataset & Method & Level 1 (0.01) & Level 2 (0.0422) & Level 3 (0.0744) & Level 4 (0.1067) & Level 5 (0.1389) & Level 6 (0.1711) & Level 7 (0.2033) & Level 8 (0.2356) & Level 9 (0.2678) & Level 10 (0.3) \\\hline

\multirow{4}{*}{MNIST} & Gaussian & \textbf{86.56 $\pm$ 0.07} & \textbf{85.77 $\pm$ 0.08} & \textbf{83.94 $\pm$ 0.20} & 81.49 $\pm$ 0.22 & 77.80 $\pm$ 0.35 & \textbf{73.88 $\pm$ 0.20} & \textbf{69.67 $\pm$ 0.39} & \textbf{65.06 $\pm$ 0.39} & \textbf{60.69 $\pm$ 0.44} & \textbf{56.38 $\pm$ 0.28} \\ 
 & Sigmoid  & 85.86 $\pm$ 0.06 & \textbf{85.35 $\pm$ 0.18} & \textbf{84.01 $\pm$ 0.18} & \textbf{81.80 $\pm$ 0.25} & \textbf{79.01 $\pm$ 0.43} & \textbf{75.28 $\pm$ 0.28} & \textbf{71.41 $\pm$ 0.38} & \textbf{66.91 $\pm$ 0.24} & \textbf{62.96 $\pm$ 0.45} & \textbf{58.96 $\pm$ 0.33} \\ 
 & Gelu     & 85.53 $\pm$ 0.11 & 85.09 $\pm$ 0.13 & \textbf{83.85 $\pm$ 0.20} & \textbf{81.85 $\pm$ 0.31} & \textbf{79.12 $\pm$ 0.22} & \textbf{75.67 $\pm$ 0.29} & \textbf{72.16 $\pm$ 0.40} & \textbf{67.92 $\pm$ 0.37} & \textbf{64.15 $\pm$ 0.26} & \textbf{60.19 $\pm$ 0.38} \\ 
 & Random   & 85.86 $\pm$ 0.06 & 85.11 $\pm$ 0.11 & 83.79 $\pm$ 0.12 & 81.51 $\pm$ 0.26 & 78.19 $\pm$ 0.29 & 73.21 $\pm$ 0.38 & 66.62 $\pm$ 0.34 & 59.15 $\pm$ 0.44 & 51.67 $\pm$ 0.44 & 44.67 $\pm$ 0.60 \\ \hline

 \multirow{4}{*}{Coil100}  & Gaussian & \textbf{97.35 $\pm$ 0.09} & \textbf{92.78 $\pm$ 0.34} & 77.31 $\pm$ 0.76 & 53.90 $\pm$ 0.78 & \textbf{32.42 $\pm$ 0.71} & \textbf{18.41 $\pm$ 0.91} & \textbf{10.54 $\pm$ 1.25} & \textbf{7.54 $\pm$ 0.71} & \textbf{5.09 $\pm$ 0.65} & \textbf{4.07 $\pm$ 0.45} \\
 & Sigmoid  & \textbf{95.81 $\pm$ 0.14} & 88.85 $\pm$ 0.48 & 71.87 $\pm$ 0.82 & 48.56 $\pm$ 0.95 & \textbf{27.98 $\pm$ 0.86} & \textbf{15.41 $\pm$ 0.97} & \textbf{9.11 $\pm$ 0.62} & \textbf{6.21 $\pm$ 0.54} & \textbf{4.63 $\pm$ 0.22} & \textbf{3.62 $\pm$ 0.31} \\
 & Gelu     & \textbf{94.35 $\pm$ 0.20} & 85.19 $\pm$ 0.72 & 64.35 $\pm$ 0.98 & 39.83 $\pm$ 1.26 & 21.34 $\pm$ 0.84 & 11.80 $\pm$ 0.91 & \textbf{6.82 $\pm$ 0.59} & \textbf{4.88 $\pm$ 0.34} & \textbf{3.69 $\pm$ 0.40} & \textbf{2.95 $\pm$ 0.32} \\
 & Random   & 93.33 $\pm$ 0.07 & 90.68 $\pm$ 0.23 & \textbf{81.06 $\pm$ 0.38} & \textbf{58.30 $\pm$ 0.76} & 27.16 $\pm$ 0.94 & 10.15 $\pm$ 0.86 & 4.13 $\pm$ 0.38 & 2.37 $\pm$ 0.28 & 1.44 $\pm$ 0.26 & 1.18 $\pm$ 0.26 \\
\hline

 \multirow{4}{*}{Isolet} & Gaussian & \textbf{94.69 $\pm$ 0.19} & \textbf{94.45 $\pm$ 0.45} & \textbf{93.70 $\pm$ 0.33} & \textbf{93.39 $\pm$ 0.62} & \textbf{92.57 $\pm$ 0.64} & \textbf{90.64 $\pm$ 1.04} & \textbf{89.48 $\pm$ 0.85} & \textbf{86.95 $\pm$ 0.75} & \textbf{85.12 $\pm$ 1.14} & \textbf{81.77 $\pm$ 1.45} \\ 
 & Sigmoid  & \textbf{94.29 $\pm$ 0.11} & \textbf{94.39 $\pm$ 0.43} & \textbf{94.07 $\pm$ 0.50} & \textbf{93.19 $\pm$ 0.86} & \textbf{92.73 $\pm$ 0.55} & \textbf{90.95 $\pm$ 0.95} & \textbf{89.31 $\pm$ 1.21} & \textbf{87.83 $\pm$ 1.09} & \textbf{85.82 $\pm$ 1.10} & \textbf{83.53 $\pm$ 1.39} \\ 
 & Gelu     & \textbf{93.20 $\pm$ 0.28} &\textbf{ 93.27 $\pm$ 0.62} & \textbf{93.09 $\pm$ 0.34} & \textbf{92.55 $\pm$ 0.85} & \textbf{91.95 $\pm$ 0.55} & \textbf{90.35 $\pm$ 0.70} & \textbf{89.08 $\pm$ 0.66} & \textbf{86.17 $\pm$ 1.42} & \textbf{85.55 $\pm$ 1.19} & \textbf{81.73 $\pm$ 1.12} \\ 
 & Random  & 93.04 $\pm$ 0.17 & 93.01 $\pm$ 0.60 & 92.00 $\pm$ 0.81 & 90.65 $\pm$ 0.90 & 88.92 $\pm$ 0.59 & 86.92 $\pm$ 1.15 & 83.55 $\pm$ 1.19 & 80.43 $\pm$ 1.05 & 77.41 $\pm$ 1.46 & 72.09 $\pm$ 1.67 \\ 
\hline

\multirow{4}{*}{Abalone} 
 & Gaussian & \textbf{0.0809 $\pm$ 0.0008} & \textbf{0.1759 $\pm$ 0.0023} & \textbf{0.2930 $\pm$ 0.0056} & \textbf{0.4145 $\pm$ 0.0048} & \textbf{0.5400 $\pm$ 0.0097} & \textbf{0.6718 $\pm$ 0.0089} & \textbf{0.8032 $\pm$ 0.0145} & \textbf{0.9719 $\pm$ 0.0250} & \textbf{1.1285 $\pm$ 0.0264} & \textbf{1.2805 $\pm$ 0.0217} \\ 
 & Sigmoid  & 0.1075 $\pm$ 0.0015 & 0.3453 $\pm$ 0.0043 & 0.5977 $\pm$ 0.0103 & 0.8576 $\pm$ 0.0113 & 1.1103 $\pm$ 0.0203 & 1.3709 $\pm$ 0.0214 & 1.6235 $\pm$ 0.0386 & 1.9081 $\pm$ 0.0325 & 2.1901 $\pm$ 0.0357 & 2.4760 $\pm$ 0.0392 \\ 
 & Gelu     & 0.1152 $\pm$ 0.0022 & 0.3817 $\pm$ 0.0054 & 0.6635 $\pm$ 0.0133 & 0.9565 $\pm$ 0.0139 & 1.2331 $\pm$ 0.0185 & 1.5282 $\pm$ 0.0232 & 1.7960 $\pm$ 0.0376 & 2.1144 $\pm$ 0.0373 & 2.4157 $\pm$ 0.0369 & 2.7214 $\pm$ 0.0640 \\ 
 & Random   & 0.0919 $\pm$ 0.0010 & 0.2509 $\pm$ 0.0032 & 0.4247 $\pm$ 0.0077 & 0.5992 $\pm$ 0.0087 & 0.7642 $\pm$ 0.0108 & 0.9244 $\pm$ 0.0149 & 1.0753 $\pm$ 0.0260 & 1.2247 $\pm$ 0.0223 & 1.3754 $\pm$ 0.0139 & 1.5158 $\pm$ 0.0240 \\ \hline

\multirow{4}{*}{Weather Izmir} 
 & Gaussian & 0.0201 $\pm$ 0.0001 & 0.0214 $\pm$ 0.0004 & 0.0236 $\pm$ 0.0007 & 0.0273 $\pm$ 0.0009 & 0.0304 $\pm$ 0.0009 & 0.0357 $\pm$ 0.0009 & 0.0402 $\pm$ 0.0009 & 0.0454 $\pm$ 0.0013 & \textbf{0.0504 $\pm$ 0.0016} & 0.0559 $\pm$ 0.0018 \\ 
 & Sigmoid  & 0.0196 $\pm$ 0.0001 & 0.0209 $\pm$ 0.0003 & 0.0233 $\pm$ 0.0005 & 0.0270 $\pm$ 0.0008 & \textbf{0.0302 $\pm$ 0.0008} & \textbf{0.0352 $\pm$ 0.0008} & \textbf{0.0399 $\pm$ 0.0011} & \textbf{0.0448 $\pm$ 0.0013} & \textbf{0.0501 $\pm$ 0.0014} & \textbf{0.0552 $\pm$ 0.0020} \\ 
 & Gelu     & 0.0216 $\pm$ 0.0001 & 0.0228 $\pm$ 0.0003 & 0.0249 $\pm$ 0.0006 & 0.0284 $\pm$ 0.0009 & 0.0314 $\pm$ 0.0008 & 0.0364 $\pm$ 0.0011 & 0.0409 $\pm$ 0.0011 & 0.0458 $\pm$ 0.0013 & 0.0509 $\pm$ 0.0016 & 0.0562 $\pm$ 0.0020 \\ 
 & Random   & \textbf{0.0187 $\pm$ 0.0001} & \textbf{0.0201 $\pm$ 0.0004} & \textbf{0.0227 $\pm$ 0.0005} & \textbf{0.0266 $\pm$ 0.0008} & 0.0300 $\pm$ 0.0007 & 0.0353 $\pm$ 0.0006 & 0.0400 $\pm$ 0.0010 & 0.0452 $\pm$ 0.0012 & 0.0506 $\pm$ 0.0014 & 0.0558 $\pm$ 0.0018 \\ \hline

 \multirow{4}{*}{Housing}  
 & Gaussian & \textbf{0.1085 $\pm$ 0.0010} & \textbf{0.1187 $\pm$ 0.0046} & \textbf{0.1398 $\pm$ 0.0070} & \textbf{0.1782 $\pm$ 0.0103} & \textbf{0.2132 $\pm$ 0.0097} & \textbf{0.2758 $\pm$ 0.0218} & \textbf{0.3182 $\pm$ 0.0297} & \textbf{0.3846 $\pm$ 0.0192} & \textbf{0.4672 $\pm$ 0.0463} & \textbf{0.5721 $\pm$ 0.0665} \\ 
 & Sigmoid  & \textbf{0.1009 $\pm$ 0.0011} & \textbf{0.1099 $\pm$ 0.0033} & \textbf{0.1252 $\pm$ 0.0046} & \textbf{0.1530 $\pm$ 0.0082} & \textbf{0.1857 $\pm$ 0.0117} & \textbf{0.2307 $\pm$ 0.0134} & \textbf{0.2867 $\pm$ 0.0160} & \textbf{0.3225 $\pm$ 0.0181} & \textbf{0.4158 $\pm$ 0.0331} & \textbf{0.4597 $\pm$ 0.0389} \\ 
 & Gelu     & \textbf{0.1076 $\pm$ 0.0008} & \textbf{0.1154 $\pm$ 0.0037} & \textbf{0.1264 $\pm$ 0.0048} & \textbf{0.1482 $\pm$ 0.0064} & \textbf{0.1703 $\pm$ 0.0090} & \textbf{0.2036 $\pm$ 0.0057} & \textbf{0.2365 $\pm$ 0.0094} & \textbf{0.2560 $\pm$ 0.0157} & \textbf{0.3054 $\pm$ 0.0244} & \textbf{0.3350 $\pm$ 0.0215} \\ 
 & Random   & 0.1180 $\pm$ 0.0010 & 0.1278 $\pm$ 0.0055 & 0.1529 $\pm$ 0.0075 & 0.1916 $\pm$ 0.0107 & 0.2306 $\pm$ 0.0171 & 0.3161 $\pm$ 0.0264 & 0.3826 $\pm$ 0.0220 & 0.4809 $\pm$ 0.0315 & 0.6363 $\pm$ 0.0542 & 0.7455 $\pm$ 0.0535 \\ \hline

\end{tabular}
}
\caption{Performance at varying noise levels. The metric is F1-score or RMSE, depending on the task. A method improving BLS (random) is highlighted in bold. \label{tab:robustPerformance}}

\end{sidewaystable}

\end{document}